\documentclass[11pt]{article}

\usepackage[letterpaper,margin=1in]{geometry}
\usepackage{changepage}
\usepackage{fancyhdr}
\usepackage{times}

\usepackage{microtype}
\usepackage{graphicx}
\usepackage{booktabs}
\usepackage{natbib}
\usepackage{hyperref}

\usepackage{url}

\usepackage{amsmath}
\usepackage{amssymb}
\usepackage{mathtools}
\usepackage{amsthm}
\usepackage{latexsym}
\usepackage{xspace}
\usepackage{array}
\usepackage{multirow}
\usepackage{colortbl}
\usepackage{xcolor}
\usepackage{enumitem}
\usepackage{pifont}
\usepackage{arydshln}
\usepackage{algorithm}
\usepackage{algorithmic}
\usepackage{wrapfig}
\usepackage{needspace}
\usepackage[capitalize,noabbrev]{cleveref}
\usepackage[breakable,skins]{tcolorbox}

\newenvironment{finalgroup}{\par\begingroup\color{black}}{\par\endgroup}

\newcommand{\orch}{\mathcal{O}}               
\newcommand{\pool}{\mathcal{P}}               
\newcommand{\env}{\mathcal{E}}               
\newcommand{\traj}{\tau}                      
\newcommand{\policy}{\pi_\theta}              
\newcommand{\reward}{R}                       
\newcommand{\adv}{\hat{A}}                    
\newcommand{\query}{q}                        

\theoremstyle{plain}

\theoremstyle{definition}

\theoremstyle{remark}

\newcommand{\morl}{\textsc{MORL}\xspace}

\newcommand{\react}{\textsc{ReAct}\xspace}
\newcommand{\selfask}{\textsc{SelfAsk}\xspace}
\newcommand{\stepback}{\textsc{StepBack}\xspace}
\newcommand{\verify}{\textsc{Verify}\xspace}
\newcommand{\breadth}{\textsc{Breadth}\xspace}
\newcommand{\grpo}{\textsc{GRPO}\xspace}

\newcommand{\curr}{\boldsymbol{\omega}}

\definecolor{ours_blue}{rgb}{0.17, 0.45, 0.71}
\definecolor{best_green}{rgb}{0.18, 0.55, 0.34}

\renewcommand{\headrulewidth}{0pt}
\title{Breaking the Orchestration Monoculture: \\
Training Generalizable LLM Agents via Multi-Orchestration RL}

\author{Zijing Zhang\textsuperscript{1,2,\dag},
Xufang Luo\textsuperscript{2,\textdaggerdbl},
Zhiyuan He\textsuperscript{2},
Dongsheng Li\textsuperscript{2},
Yuqing Yang\textsuperscript{2}\\[0.4em]
\textsuperscript{1}Peking University\quad
\textsuperscript{2}Microsoft Research Asia}

\date{}

\begin{document}

\vspace{-0.25in}
\maketitle
\thispagestyle{fancy}
\let\thefootnote\relax\footnotetext{\textsuperscript{\dag} Work done during an internship at Microsoft Research Asia. Contact: \href{mailto:zijingzhang@stu.pku.edu.cn}{zijingzhang@stu.pku.edu.cn}.}
\let\thefootnote\relax\footnotetext{\textsuperscript{\textdaggerdbl} Corresponding author.}
\let\thefootnote\relax\footnotetext{\textsuperscript{*} Code is available at \url{https://github.com/zzjweb/AgentMORL}.}

\begin{abstract}
\begin{adjustwidth}{-0.2in}{-0.2in}
Reinforcement learning (RL) has become the dominant paradigm for training LLM-based agents on tool-use tasks, yet most existing work trains under a single fixed orchestration such as \react throughout the RL process.
Orchestrations are not neutral wrappers: they encode distinct inductive biases in problem decomposition and tool use, yielding complementary task type specific strengths.
This orchestration monoculture therefore prevents agents from learning jointly from diverse reasoning strategies and limits generalization across tasks.
We therefore introduce \textbf{Multi-Orchestration Reinforcement Learning (\morl)}, which jointly trains a shared policy over a fixed pool of structurally diverse orchestrations through independent per-orchestration \grpo groups.
We further observe that the training value of an orchestration drifts as the policy's capability grows, so early winners may cap the long-run ceiling or even collapse, while complex orchestrations only pay off once the policy can exploit them.
We further propose \textbf{D-\morl}, which uses Discounted-UCB (D-UCB) to efficiently select a subset of orchestrations.
D-\morl reallocates rollout budget toward currently valuable orchestrations while keeping temporarily degraded or initially disadvantaged orchestrations recoverable through exploration.
On seven Search QA benchmarks, \morl outperforms a rollout-matched single-orchestration baseline by 5.3 EM points on average, with notable gains on OOD multi-hop sets (+7.8 on Bamboogle, +5.7 on MuSiQue).
It also achieves consistent improvements on ALFWorld and WebShop, demonstrating strong task generalizability and robust orchestration adaptability across model sizes and domains.

\end{adjustwidth}
\end{abstract}

\section{Introduction}
\label{sec:intro}

Training LLM-based agents to use external tools via reinforcement learning (RL) has gained significant momentum since the success of outcome-supervised RL for mathematical reasoning~\citep{guo2025deepseekr1}.
A growing body of work demonstrates that RL can train agents to invoke search engines~\citep{jin2025searchr1,gigpo2025,zerosearch2025}, execute SQL queries~\citep{li2024bird}, navigate web interfaces~\citep{yao2022webshop,navgrpo2025}, and complete complex multi-step tasks through extended interactive trajectories.

\begin{figure}[t]
  \centering
  \includegraphics[width=\linewidth]{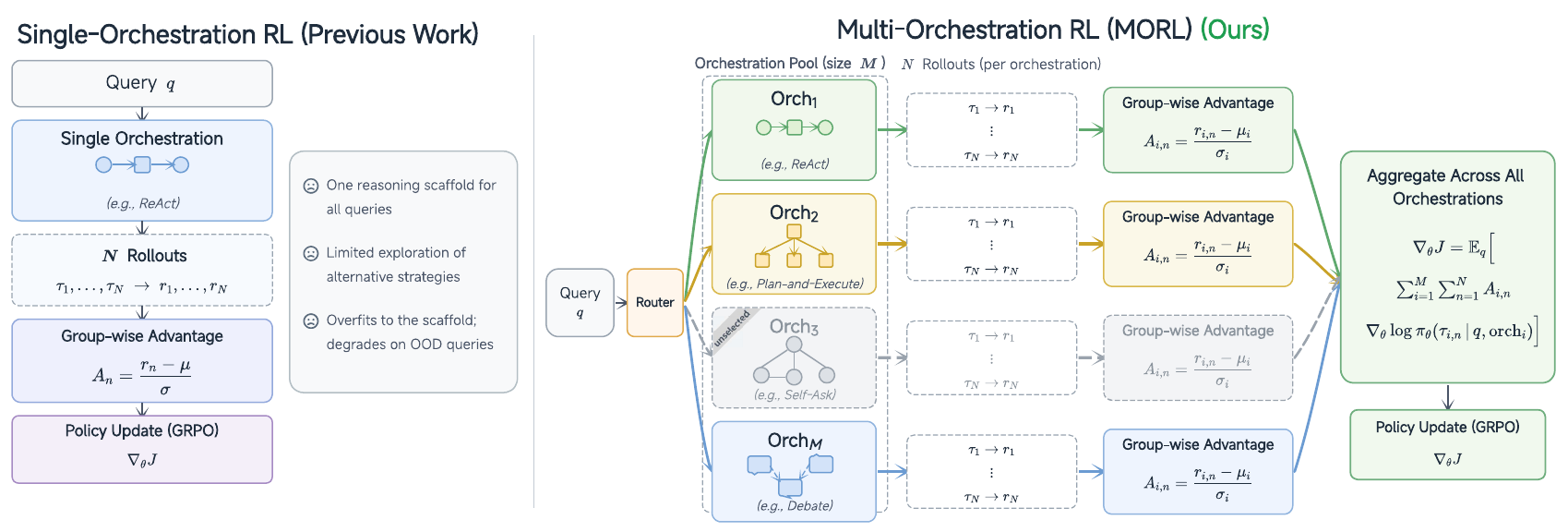}
  \caption{Existing pipelines treat orchestration as a static, one-shot choice fixed before training (left), while \morl maintains a diverse orchestration pool and the self-evolving curriculum uses D-UCB to adapt training-time allocation as orchestration rewards drift and arms degrade (right).}
  \label{fig:intro}
\end{figure}

Most of these pipelines commit to a single orchestration, such as \react~\citep{yao2023react}, Reflexion~\citep{shinn2023reflexion}, or Plan-and-Solve~\citep{wang2023planandsolve}, and keep it fixed throughout training, an \emph{orchestration monoculture}.
The choice of reasoning scaffold is thus a hidden hyperparameter of agentic RL, one that is almost never exposed to optimization.
What is less noticed is that even when the community does optimize this choice, it does so statically. Practitioners pick an orchestration by hand; automated approaches search over workflow structures offline against a frozen policy~\citep{zhang2025aflow,hu2024adas,shang2024agentsquare}; and recent self-evolving agent systems rewrite their own scaffolding in an offline outer loop driven by an external evaluator~\citep{zhang2025dgm,hebbar2026sia}.
All of these paradigms evolve the orchestration only at test time, on a static policy that is about to change.

An orchestration is not a neutral wrapper: each one encodes a distinct inductive bias about how to decompose a problem and when to invoke tools, so different orchestrations yield their largest gains on different task types.
A decomposition-heavy scaffold helps compositional multi-hop questions but adds little to single-hop recall, while a verification-heavy one pays off mainly when evidence conflicts.
These differences give rise to complementary strengths: no single scaffold is best suited to every task, and a diverse pool exposes the policy to complementary reasoning strategies during training.

We therefore introduce \textbf{Multi-Orchestration Reinforcement Learning (\morl)}, which jointly trains a shared policy on a fixed pool of structurally diverse orchestrations.
An LLM prepares the pool offline as executable code.
For each training query, every orchestration defines an independent \grpo rollout group with per-group advantage normalization, and all groups jointly update the shared policy.
Rather than committing to a single reasoning scaffold, \morl allows the policy to learn from multiple orchestrations on the same training queries without changing the reward function or the underlying RL algorithm.

At the same time, the training value of an orchestration is not stationary.
During RL, the policy's capability improves, and the effectiveness of different orchestrations can drift with it.
Early in training, a simple linear loop may yield the highest reward; as capability grows, complex scaffolds that initially produced little reward can improve substantially.
Our training dynamics show that \react can enter training with the highest reward yet undergo tool atrophy on small models, while other orchestrations improve over training.
Static selection therefore falls into an \emph{early-winner trap}: it commits to a scaffold that looks best at the starting line but may subsequently degrade.
A fixed allocation cannot track these changes in reward dynamics and orchestration stability.

If the training-time value of an orchestration drifts with capability, the curriculum over orchestrations should evolve with it.
We therefore introduce the \textbf{self-evolving orchestration curriculum}: a fixed pool whose training-time allocation is routed online by the policy's own reward stream, with no external evaluator in the loop.
We formulate orchestration routing as a non-stationary bandit during training and instantiate the curriculum as \textbf{D-\morl} with Discounted-UCB (D-UCB) routing~\citep{garivier2011ucb}.
D-UCB maintains discounted reward statistics for each orchestration and reallocates the rollout budget toward the currently most valuable orchestrations, while its exploration bonus keeps degraded scaffolds recoverable.

We evaluate on three task domains: open-domain QA with search (seven benchmarks), embodied planning (ALFWorld), and web navigation (WebShop).
\morl improves over the rollout-matched single-orchestration baseline by 5.3 EM points on average on Search QA (43.3\% vs.~38.0\% with Qwen2.5-3B-Ins), with improvements on out-of-distribution multi-hop sets, and held-out-orchestration tests show substantially smaller degradation under unseen test-time formats.
Under a fixed data budget, D-\morl retains performance close to uniform \morl with about three fifths of the rollouts per training query.
Under a matched total rollout budget, reinvesting the saved rollouts into additional training queries yields modest further improvements.

Our contributions are:
\begin{itemize}[leftmargin=*,nosep]
  \item \textbf{Phenomenon.} We identify two empirical properties of orchestrations during RL: they encode distinct inductive biases with complementary task affinities, and their reward dynamics can drift or degrade as the policy's capability changes.
  \item \textbf{Framework.} We propose \morl for joint multi-orchestration training and the self-evolving orchestration curriculum, instantiated as D-\morl with D-UCB routing: a fixed pool whose training-time allocation evolves online from the policy's own reward stream.
  \item \textbf{Evidence.} Across three task domains and two model scales, \morl delivers two-level generalization (across tasks and across unseen orchestrations), and joint training yields net-positive cross-orchestration transfer that pure test-time scaffold selection cannot explain.
\end{itemize}

\section{Related Work}
\label{sec:related}

\paragraph{Agentic RL for LLMs.}
Applying reinforcement learning with verifiable rewards (RLVR)~\citep{guo2025deepseekr1} to tool-augmented LLM agents has been explored across interactive settings: search agents that interleave retrieval with reasoning~\citep{jin2025searchr1,chen2025research,zerosearch2025,stepsearch2025}, navigation and embodied control with stabilized long-horizon training~\citep{gigpo2025,yao2022webshop,shridhar2020alfworld,navgrpo2025}, and general-purpose tool use~\citep{sparl2025}.
These works share one characteristic: a single, fixed orchestration format throughout training.
\morl is orthogonal and complementary: it enriches the rollout distribution with multiple orchestrations and lets their allocation evolve with the policy.

\paragraph{Agent orchestration and its optimization.}
Orchestrations structure how agents decompose long-horizon tasks, from interleaving reasoning with action~\citep{yao2023react}, iterative self-correction~\citep{shinn2023reflexion}, and pre-execution planning~\citep{wang2023planandsolve} to role-based multi-agent pipelines~\citep{autogen2023,metagpt2023,chatdev2023} and RL-trained multi-agent systems~\citep{drmas2025,hong2025mgrpo}.
A complementary line optimizes the orchestration structure itself: workflow search over code or modular components~\citep{zhang2025aflow,hu2024adas,shang2024agentsquare,dang2025evolving}, and self-evolving systems that rewrite their scaffolding in an offline outer loop or update harness and weights jointly~\citep{zhang2025dgm,hebbar2026sia,gao2025selfevolving}.
These paradigms evolve offline or at test time against an effectively frozen policy, with an exogenous signal from an external evaluator or meta-agent.
The closest training-time counterpart, PATS~\citep{shi2026pats}, adapts textual skill entries in the prompt during RL and compresses them away as they are internalized.
Our self-evolving curriculum differs on three axes: the evolving object is the allocation over structurally diverse orchestrations rather than prompt content or scaffold code; the goal is maintained diversity for generalization rather than internalization and compression; and the signal is endogenous, namely the policy's own reward stream.

\paragraph{Data augmentation and curriculum learning.}
Broader training distributions yield more robust generalization, from bootstrapped instructions and curated agent trajectories in SFT~\citep{selfinstruct2023,fireact2023,agenttuning2023,longpre2023datamixing} to environment randomization in robot RL~\citep{tobin2017domain} and mixed off-policy/on-policy rollouts in agent RL~\citep{luffy2025}.
\morl diversifies at the orchestration level instead: the same query is presented under multiple reasoning templates, injecting diversity into the online rollout distribution at no additional data cost.
The curriculum view further connects to curriculum learning~\citep{bengio2009curriculum} and self-paced learning~\citep{kumar2010selfpaced}, where the learner's own signal schedules the training data; we schedule reasoning structures rather than instances, driven by verifiable rewards rather than instance loss.

\section{Method: Multi-Orchestration RL}
\label{sec:method}

\begin{figure*}[t]
  \centering
  \includegraphics[width=\linewidth]{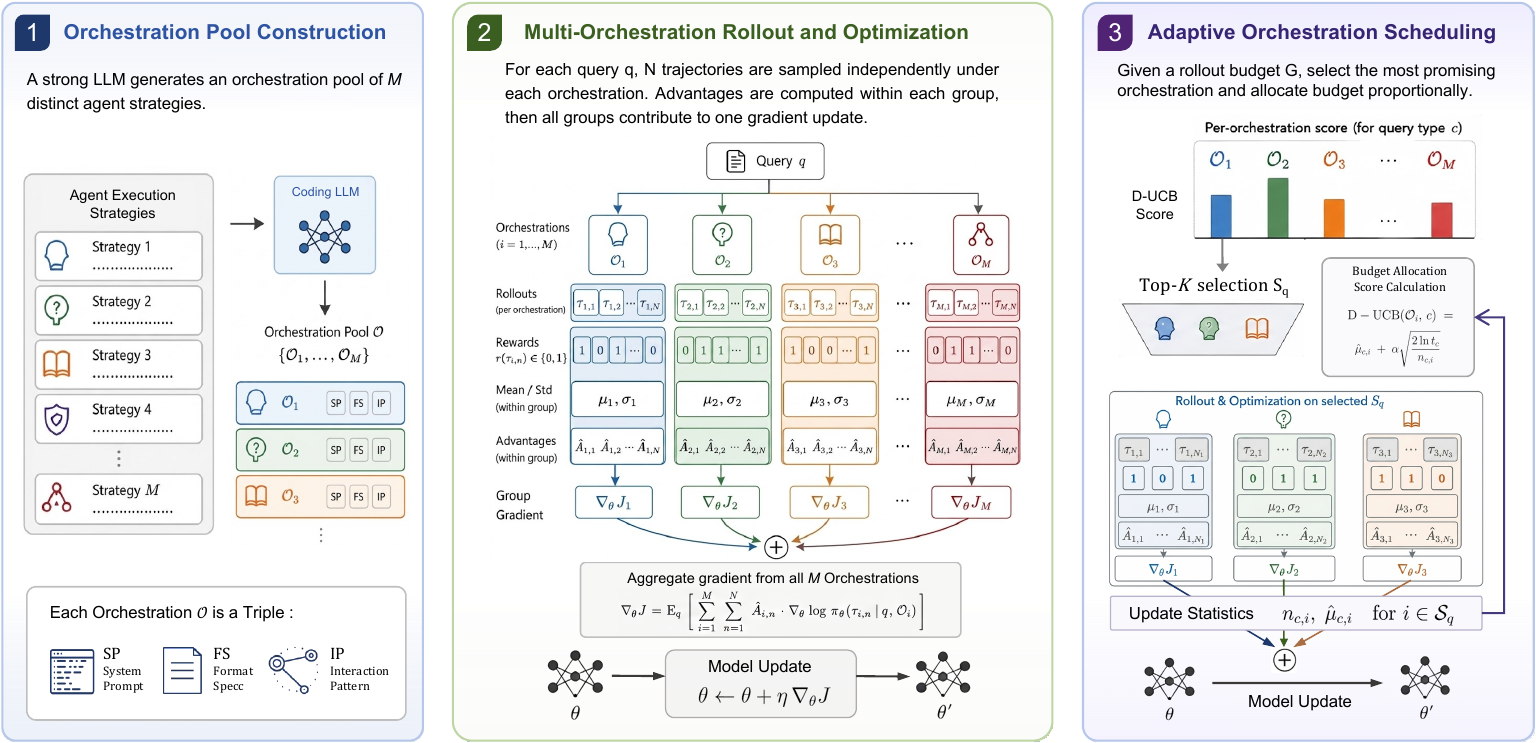}
  \caption{Overview of \morl: (1) a closed-source LLM generates the orchestration pool offline; (2) each training query launches independent rollout groups per orchestration with per-group GRPO normalization; (3) D-MORL evolves the curriculum by adaptively allocating the rollout budget across orchestrations as the policy's capability drifts.}
  \label{fig:method}
\end{figure*}

\subsection{Problem Formulation}
\label{sec:formulation}

We consider an LLM agent $\policy$ interacting with an environment $\env$ over multiple turns.
A trajectory is $\traj = (s_0, a_0, o_0, s_1, a_1, o_1, \ldots, s_T)$, where $s_t$ is the state, $a_t$ is the agent's action at the current turn, and $o_t$ is the environment's observation.
The agent receives a terminal reward $\reward(\traj) \in \mathbb{R}$ upon completing the task.

An \emph{orchestration} $\orch$ is a triple (\textit{SystemPrompt}, \textit{FormatSpec}, \textit{InteractionPattern}) that encodes the high-level decision-making strategy governing how the agent reasons and acts.
Different orchestrations encode different inductive biases about how to solve a task.
For instance, \react~\citep{yao2023react} assumes a linear \texttt{Thought}$\to$\texttt{Action}$\to$\texttt{Observation} loop, while \selfask~\citep{press2023measuring} decomposes the query into explicit sub-questions before issuing search calls.

\subsection{Orchestration Pool Construction}
\label{sec:pool}

We define an \emph{orchestration pool} $\pool = \{\orch_1, \ldots, \orch_M\}$ of $M$ heterogeneous strategies.
The orchestration pool is constructed offline by a closed-source LLM.
It receives a context $\mathcal{C} = (\mathcal{E}_{\mathrm{task}},\, \mathcal{I}_{\mathrm{env}})$, where $\mathcal{E}_{\mathrm{task}}$ is a description of the task domain and $\mathcal{I}_{\mathrm{env}}$ is the agent execution interface (available tool endpoints, observation schema, and the code template the agent must conform to).
Given this context, the model performs chain-of-thought reasoning to analyze the task's structural properties and then generates $M$ diverse strategies in a single pass, directly expressing each as executable agent code that invokes the specified tool endpoints:
\begin{equation}
\{\orch_1, \ldots, \orch_M\} = \mathrm{LLM}(\mathcal{E}_{\mathrm{task}},\, \mathcal{I}_{\mathrm{env}}).
\label{eq:pool_gen}
\end{equation}
Each $\orch_i$ is therefore a runnable code module that can be directly embedded into the rollout loop.
This generation is performed once offline.
Representative orchestration examples and the system-prompt templates for our experimental setup are provided in Appendix~\ref{app:implementation}.

\subsection{Multi-Orchestration Rollout}
\label{sec:rollout}

For each training query $\query$, \morl generates $N$ rollout trajectories independently for each orchestration $\orch_i \in \pool$:
\begin{equation}
\traj_{i,1}, \ldots, \traj_{i,N}
\;\sim\; \policy(\cdot \mid \query, \orch_i),
\quad i = 1, \ldots, M.
\end{equation}
Each orchestration thus defines its own rollout group of size $N$.

The reward for each trajectory combines an outcome reward with an optional format reward:
\begin{equation}
\reward(\traj_{i,n}) = \reward_{\mathrm{correct}}(\traj_{i,n}) + \lambda \cdot \reward_{\mathrm{format}}(\traj_{i,n}),
\end{equation}
where $\reward_{\mathrm{correct}}$ is the correctness signal (depends on the task type), $\reward_{\mathrm{format}} \in \{0, 1\}$ checks adherence to the orchestration's format specification, and $\lambda \geq 0$ controls the format weight.

\begin{finalgroup}
This design distinguishes interface compliance from task solving, consistent with the accuracy/format reward distinction in DeepSeek-R1~\citep{guo2025deepseekr1}.
\end{finalgroup}

Because every orchestration attempts the same query under a shared correctness metric, each trajectory provides an independent training signal on the same data point, effectively multiplying the useful gradient updates extracted per query.

\subsection{GRPO with Multi-Orchestration}
\label{sec:grpo}

\morl computes group-relative advantages within each orchestration group, following \grpo~\citep{shao2024deepseekmath}:
\begin{equation}
\adv_{i,n} = \frac{\reward(\traj_{i,n}) - \mu_{\query,i}}{\sigma_{\query,i}},
\end{equation}
where $\mu_{\query,i}$ and $\sigma_{\query,i}$ are the mean and standard deviation of rewards within group $(\query, \orch_i)$.

The policy gradient objective aggregates over all $M$ groups:
\begin{equation}
\label{eq:morl_objective}
\nabla_\theta J = \mathbb{E}_{\query} \left[
\sum_{i=1}^{M} \sum_{n=1}^{N}
\adv_{i,n} \cdot \nabla_\theta \log \policy(\traj_{i,n} \mid \query, \orch_i)
\right] - \beta\,\nabla_\theta D_{\mathrm{KL}}\!\bigl(\policy \,\|\, \pi_{\mathrm{ref}}\bigr).
\end{equation}
Eq.~\eqref{eq:morl_objective} is the standard \grpo objective~\citep{shao2024deepseekmath} in our fully on-policy setting: the complete objective weights each advantage by the PPO-clipped importance ratio $\policy / \pi_{\theta_{\mathrm{old}}}$, but every batch is sampled from the current policy and used for a single update, so the ratio is identically one and the clip is inactive; the KL term ties the policy to the initial checkpoint $\pi_{\mathrm{ref}}$ ($\beta$ in Appendix~\ref{app:hyperparams}).
Different orchestrations expose distinct facets of the same query, so the per-group advantage signals are complementary rather than redundant: joint optimization over all $M$ groups broadens the solution trajectories the model is rewarded for rather than overfitting to a single scaffold.

\subsection{Adaptive Orchestration Scheduling}
\label{sec:ucb_morl}

\paragraph{The orchestration curriculum.}
We call the allocation of the rollout budget across the pool the \emph{orchestration curriculum}.
Formally, at training step $t$ and for a query of task type $c$, the curriculum is a distribution $\curr_{c,t} = (\omega_1, \ldots, \omega_M)$ over $\pool$, where $\omega_i$ is the share of the budget assigned to orchestration $\orch_i$.
Standard \morl uses a constant curriculum, $\omega_i = 1/M$ for all $t$.
Our central claim is that the curriculum should \emph{self-evolve}: because the policy $\policy$ changes throughout training, the value of each orchestration as a training environment drifts with it (\S\ref{sec:analysis_passk}), so a fixed allocation is suboptimal by construction.
We deliberately evolve the curriculum by \emph{reconfiguring rather than rewriting}: the pool stays fixed, and only the allocation $\curr_{c,t}$ moves.
Mutating the orchestrations themselves mid-training would make the rollout distribution discontinuously non-stationary and destabilize the RL loop; Appendix~\ref{app:mutation} illustrates this failure mode.

Standard \morl allocates the rollout budget uniformly across all $M$ orchestrations.
When the total budget is limited, it is natural to ask: \emph{which orchestrations are most valuable for a given query, and can we focus the budget on them?}
We address this with \textbf{D-MORL} (MORL with D-UCB routing), which frames orchestration selection as a \emph{non-stationary bandit}: each orchestration is an arm whose expected reward drifts as the policy $\policy$ evolves during training.
We adopt the Discounted UCB (D-UCB) criterion of \citet{garivier2011ucb} to track this drift.
The routing signal is fully endogenous: the discounted statistics are computed from the policy's own rollout rewards, with no external evaluator, meta-agent, or human-designed schedule in the loop.

\paragraph{Setup.}
Let $\mathcal{C}$ be a set of task types, where each query $\query$ belongs to exactly one type $c \in \mathcal{C}$ determined by the dataset it originates from.
For each orchestration $\orch_i$ and task type $c$, we maintain running statistics with discount factor $\gamma \in (0,1)$:
\begin{align}
\tilde{n}_{c,i}(t) &= \textstyle\sum_{s \leq t} \gamma^{t-s}\,\mathbf{1}[\orch_i \text{ selected for type-}c\text{, step }s], \notag \\
\tilde{\mu}_{c,i}(t) &= \frac{\sum_{s\leq t}\gamma^{t-s}\,r_{c,i}(s)\,\mathbf{1}[\cdots]}{\tilde{n}_{c,i}(t)}.
\end{align}
Exponential discounting down-weights stale observations, allowing statistics to track the current reward level as the policy drifts.

\paragraph{D-UCB score.}
Given a query $\query$ of type $c$ at training step $t_c$, the D-UCB score for orchestration $\orch_i$ is:
\begin{equation}
\mathrm{D\text{-}UCB}(\orch_i, c)
= \tilde{\mu}_{c,i} + \alpha \sqrt{\frac{2 \ln t_c}{\tilde{n}_{c,i}}},
\label{eq:ducb}
\end{equation}
where $\alpha > 0$ is an exploration coefficient.

\paragraph{Per-query scheduling.}
For each query $\query$ of type $c$:
\begin{enumerate}[nosep,leftmargin=*]
    \item Compute $\mathrm{D\text{-}UCB}(\orch_i, c)$ for all $i \in [M]$.
    \item Select the top-$K$ orchestrations: $\mathcal{S}_\query = \mathrm{Top}\text{-}K\bigl(\{\mathrm{D\text{-}UCB}(\orch_i, c)\}_{i=1}^M\bigr)$.
    \item Each selected orchestration independently generates rollouts $\to$ per-group advantages $\to$ gradient update for $\policy$.
    \item Update discounted statistics $\tilde{n}_{c,i}$ and $\tilde{\mu}_{c,i}$ for all $\orch_i \in \mathcal{S}_\query$.
\end{enumerate}

\begin{table*}[t]
\centering
\scriptsize
\setlength{\tabcolsep}{1.5pt}
\renewcommand{\arraystretch}{0.85}
\setlength{\aboverulesep}{0.25em}
\setlength{\belowrulesep}{0.25em}
\caption{Exact match (\%) on Search QA benchmarks under a matched rollout budget. $^{*}$: in-distribution (ID); $^{\dagger}$: out-of-distribution (OOD). Best result per column in \textbf{bold}; second-best \underline{underlined}. All methods are trained and evaluated under unified settings and dataset splits; for ExpandSearch, we use a same-scale model as the Squeezer component to avoid knowledge leakage. D-\morl reinvests the rollouts that uniform allocation spends on degraded arms into additional training queries. The data-budget-matched counterpart is reported in Appendix~\ref{app:data_budget}.}
\label{tab:main_searchqa}
\begin{tabular*}{\textwidth}{@{\extracolsep{\fill}}l*{8}{c}@{}}
\toprule
\textbf{Method} & \textbf{NQ}$^{*}$ & \textbf{TriviaQA}$^{\dagger}$ & \textbf{PopQA}$^{\dagger}$ & \textbf{HotpotQA}$^{*}$ & \textbf{2Wiki}$^{\dagger}$ & \textbf{MuSiQue}$^{\dagger}$ & \textbf{Bamboogle}$^{\dagger}$ & \textbf{Avg} \\
\midrule
\multicolumn{9}{l}{\textbf{Qwen2.5-3B-Ins}} \\
\multicolumn{9}{l}{\quad\textit{General baselines}} \\
\quad ZeroSearch                    & 41.4 & 57.4 & 44.8 & 27.4 & 30.0 &  9.8 & 11.1 & 31.7 \\
\quad Search-R1                     & 34.1 & 54.5 & 37.8 & 32.4 & 31.9 & 10.3 & 26.4 & 32.5 \\
\quad GiGPO                         & 41.6 & 59.3 & 43.6 & 36.9 & 38.0 & 13.3 & 30.7 & 37.6 \\
\quad Router-R1                     & 40.2 & \underline{63.6} & 40.4 & 38.1 & 36.3 & 14.4 & 31.2 & 37.7 \\
\quad ExpandSearch                  & 43.5 & 60.8 & 43.6 & 38.2 & 37.8 & 15.4 & 31.2 & 38.6 \\
\noalign{\vskip 1pt}\hdashline\noalign{\vskip 1pt}
\multicolumn{9}{l}{\quad\textit{Single-Orchestration RL}} \\
\quad \react                        & 14.9 & 30.3 & 14.5 & 26.9 & 22.2 &  7.8 & 14.9 & 18.8 \\
\quad\quad +~RL                     & 40.0 & 50.3 & 40.2 & 42.9 & 38.1 & 18.8 & 35.6 & 38.0 \\
\quad Reflexion                     &  0.0 &  3.2 &  0.0 &  3.2 &  1.6 &  0.8 &  5.7 &  2.1 \\
\quad\quad +~RL                     & 44.1 & 51.9 & 39.8 & 37.7 & 36.0 & 16.7 & 32.1 & 36.9 \\
\quad Plan-and-Exec                 &  0.0 &  0.0 &  0.0 &  0.8 &  0.0 &  0.8 &  1.6 &  0.5 \\
\quad\quad +~RL                     & 42.3 & 55.1 & 46.0 & 37.7 & 36.5 & 15.0 & 35.1 & 38.2 \\
\noalign{\vskip 1pt}\hdashline\noalign{\vskip 1pt}
\quad \textbf{\morl (Ours)}         & \underline{48.3} & 62.6 & \textbf{51.4} & \underline{44.1} & \underline{39.3} & \underline{19.0} & \underline{38.5} & \underline{43.3} \\
\quad \textbf{D-\morl (Ours)}   & \textbf{49.3} & \textbf{63.8} & \underline{51.2} & \textbf{45.6} & \textbf{40.4} & \textbf{23.5} & \textbf{39.0} & \textbf{44.7} \\
\midrule
\multicolumn{9}{l}{\textbf{Qwen2.5-7B-Ins}} \\
\multicolumn{9}{l}{\quad\textit{General baselines}} \\
\quad ZeroSearch                    & 43.6 & \underline{65.2} & 48.8 & 34.6 & 35.2 & 18.4 & 27.8 & 39.1 \\
\quad Search-R1                     & 39.3 & 61.0 & 39.7 & 37.0 & 41.4 & 14.6 & 36.8 & 38.5 \\
\quad GiGPO                         & 46.1 & \underline{65.2} & 46.3 & 42.2 & 44.6 & 19.0 & 36.3 & 42.8 \\
\quad Router-R1                     & 40.5 & 63.4 & 40.2 & 40.5 & 46.1 & 15.4 & 30.6 & 39.5 \\
\quad ExpandSearch                  & 46.2 & 64.8 & 46.5 & 42.4 & 43.8 & 19.4 & 35.6 & 42.7 \\
\noalign{\vskip 1pt}\hdashline\noalign{\vskip 1pt}
\multicolumn{9}{l}{\quad\textit{Single-Orchestration RL}} \\
\quad \react                        & 14.7 & 32.2 & 11.3 & 24.6 & 24.9 & 13.8 & 20.5 & 20.3 \\
\quad\quad +~RL                     & 44.1 & 64.8 & 46.6 & 40.5 & 46.5 & 20.8 & 34.2 & 42.5 \\
\quad Reflexion                     &  0.0 &  0.9 &  0.0 &  0.0 &  0.9 &  0.0 &  0.0 &  0.3 \\
\quad\quad +~RL                     & 42.2 & 59.2 & 45.1 & 38.8 & 43.2 & 19.1 & 33.9 & 40.2 \\
\quad Plan-and-Exec                 &  0.5 &  1.0 &  0.0 &  1.1 &  0.6 &  0.0 &  0.8 &  0.6 \\
\quad\quad +~RL                     & 35.2 & 53.4 & 49.0 & 47.6 & 47.9 & 29.4 & 38.1 & 42.9 \\
\noalign{\vskip 1pt}\hdashline\noalign{\vskip 1pt}
\quad \textbf{\morl (Ours)}         & \underline{49.3} & \textbf{65.7} & \underline{52.6} & \underline{54.5} & \underline{51.4} & \underline{32.5} & \underline{40.2} & \underline{49.5} \\
\quad \textbf{D-\morl (Ours)}   & \textbf{51.4} & 63.2 & \textbf{53.8} & \textbf{56.9} & \textbf{52.2} & \textbf{34.2} & \textbf{41.3} & \textbf{50.4} \\
\bottomrule
\end{tabular*}
\end{table*}

\section{Experimental Setup}
\label{sec:setup}

\subsection{Tasks and Benchmarks}
\label{sec:tasks}

We evaluate \morl on three challenging, widely adopted agent benchmarks spanning multi-turn retrieval reasoning, embodied planning, and interactive navigation:
(i)~\textbf{Search QA}: open-domain QA requiring multi-turn retrieval and reasoning over web documents~\citep{jin2025searchr1}; trained on NQ and HotpotQA, evaluated on 2 in-distribution and 5 OOD benchmarks; metric is exact match (EM).
(ii)~\textbf{ALFWorld}~\citep{shridhar2020alfworld}: embodied household task completion via text-based interaction across six activity categories; metric is success rate (SR).
(iii)~\textbf{WebShop}~\citep{yao2022webshop}: e-commerce product navigation via search, click, and buy actions; metric is success rate (SR).
Full benchmark statistics and dataset splits are in Appendix~\ref{app:hyperparams}.

\subsection{Baselines}
We compare against three groups of methods.

\noindent\textbf{Single-orchestration RL.}
To isolate the contribution of multi-orchestration joint training, we independently train each orchestration with \grpo under identical data, compute, and reward settings: \react~\citep{yao2023react}, Reflexion~\citep{shinn2023reflexion}, and Plan-and-Execute~\citep{wang2023planandsolve}.
These runs correspond to the single-orchestration RL rows in Tables~\ref{tab:main_searchqa} and~\ref{tab:main_other}.

\noindent\textbf{Agentic RL baselines.}
Published methods that improve agentic RL via reward design or training strategies:
Search-R1~\citep{jin2025searchr1}: \react + \grpo on NQ+HotpotQA.
GiGPO~\citep{gigpo2025}: group-in-group advantage normalization for long-horizon tasks.
SPA-RL~\citep{sparl2025}: stepwise progress attribution reward.
ZeroSearch~\citep{zerosearch2025}: RL with simulated retrieval environments.
StepSearch~\citep{stepsearch2025}: step-level reward shaping.

\noindent\textbf{RL diversification methods.}
Methods that combine RL with diversity along a different axis than orchestration:
ExpandSearch~\citep{zhao2025expandsearch}: generates multiple query variants per search call and distills retrieved results via a frozen squeezer model, diversifying at the query level within a fixed reasoning template.
Router-R1~\citep{zhang2025routerr1}: RL-trained router that routes sub-questions to a pool of specialist LLMs, diversifying at the model level.

\subsection{Training Details}
\begin{wraptable}{r}{0.53\linewidth}
\vspace{-1.8em}
\centering
\footnotesize
\renewcommand{\arraystretch}{0.85}
\setlength{\aboverulesep}{0.25em}
\setlength{\belowrulesep}{0.25em}
\setlength{\tabcolsep}{3pt}
\caption{Success rate (\%) on ALFWorld and WebShop under a matched rollout budget. Best result per column in \textbf{bold}; second-best \underline{underlined}.}
\label{tab:main_other}
\begin{tabular}{lcc}
\toprule
\textbf{Method} & \textbf{ALFWorld$\uparrow$} & \textbf{WebShop$\uparrow$} \\
\midrule
\multicolumn{3}{l}{\textbf{Qwen2.5-1.5B-Ins}} \\
\multicolumn{3}{l}{\quad\textit{General baselines}} \\
\quad SPA-RL                       & 81.3         & 66.1          \\
\quad GiGPO                        & 83.9         & 68.6          \\
\noalign{\vskip 1pt}\hdashline\noalign{\vskip 1pt}
\multicolumn{3}{l}{\quad\textit{Single-Orchestration RL}} \\
\quad \react                      & 2.5          & 9.3          \\
\quad\quad +~RL                   & 77.4         & 70.1          \\
\quad Reflexion                   & 0.8          & 2.1          \\
\quad\quad +~RL                   & 81.0         & 65.2          \\
\quad Plan-and-Exec               & 1.7          & 3.4          \\
\quad\quad +~RL                   & 82.8         & 66.0          \\
\noalign{\vskip 1pt}\hdashline\noalign{\vskip 1pt}
\quad \textbf{\morl (Ours)}       & \underline{86.2} & \underline{76.6} \\
\quad \textbf{D-\morl (Ours)} & \textbf{86.8} & \textbf{77.5} \\
\midrule
\multicolumn{3}{l}{\textbf{Qwen2.5-7B-Ins}} \\
\multicolumn{3}{l}{\quad\textit{General baselines}} \\
\quad SPA-RL                       & 87.9         & 70.2          \\
\quad GiGPO                        & 90.1         & 75.4          \\
\noalign{\vskip 1pt}\hdashline\noalign{\vskip 1pt}
\multicolumn{3}{l}{\quad\textit{Single-Orchestration RL}} \\
\quad \react                      & 14.3         & 19.2          \\
\quad\quad +~RL                   & 85.5         & 73.7          \\
\quad Reflexion                   & 5.6          & 8.4          \\
\quad\quad +~RL                   & 88.8         & 71.1          \\
\quad Plan-and-Exec               & 9.8          & 11.2          \\
\quad\quad +~RL                   & 86.6         & 74.6          \\
\noalign{\vskip 1pt}\hdashline\noalign{\vskip 1pt}
\quad \textbf{\morl (Ours)}       & \underline{91.7} & \underline{79.3} \\
\quad \textbf{D-\morl (Ours)} & \textbf{92.3} & \textbf{80.1} \\
\bottomrule
\end{tabular}
\vspace{-5em}
\end{wraptable}
All models are trained with GRPO using the verl framework, with AdamW at learning rate $1\times10^{-6}$ and KL coefficient $0.01$.
\morl uses rollout group size $N=4$ per orchestration and $M=5$ orchestrations.
Training runs for up to 500 gradient steps on Search QA and 300 steps on ALFWorld and WebShop.
Further hyperparameter details appear in Appendix~\ref{app:hyperparams}.

\section{Results}\label{sec:results}

\subsection{Main Results}
\label{sec:main_results}

Experiments span three task domains and two model scales, evaluated under two budget matchings: rollout-matched in the main text (Tables~\ref{tab:main_searchqa} and~\ref{tab:main_other}) and data-budget-matched in Appendix~\ref{app:data_budget} (Tables~\ref{tab:data_budget} and~\ref{tab:data_budget_other}).
The conclusion is consistent under both matchings: multi-orchestration training, with the self-evolving curriculum on top, substantially raises the convergence ceiling of RL.
On Search QA, \morl attains 43.3\% average EM at 3B and 49.5\% at 7B, surpassing the most widely used fixed \react+RL baseline by $+5.3$ and $+7.0$ points respectively, with the strongest gains on out-of-distribution multi-hop sets; it likewise outperforms all single-orchestration baselines on ALFWorld and WebShop.
{\color{black} The Search QA results remain stable across three independent evaluations of each trained checkpoint (Appendix~\ref{app:multiseed}).}
This suggests the policy absorbs priors from multiple best-fit orchestrations; we analyze the source of this generalization in the next two sections.

\subsection{Training Dynamics of Different Orchestrations}
\label{sec:analysis_passk}

\Needspace{320pt}
\begin{wrapfigure}{r}{0.5\linewidth}
\vspace{-1em}
\centering
\includegraphics[width=\linewidth]{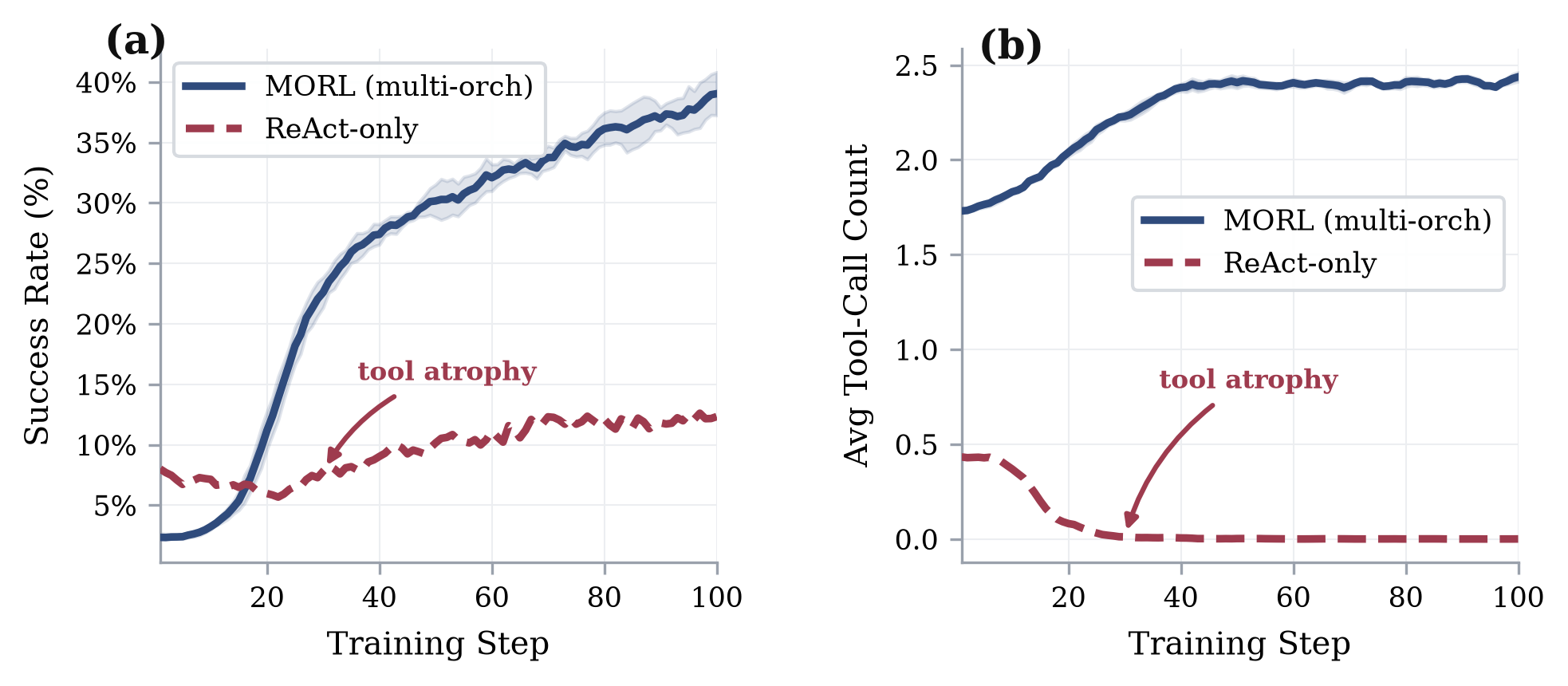}
\caption{Training dynamics of \morl and \react-only over 100 steps (Qwen2.5-1.5B-Ins). (a)~Success rate (\%); (b)~average tool-call count per step. \morl rises steadily while \react-only undergoes tool atrophy.}
\label{fig:dynamics}
\vspace{-1.2em}
\end{wrapfigure}

\paragraph{The early-winner trap.}
In retrieval-augmented search tasks with a capability-limited base model, \react exhibits the classic early-winner pattern: it enters training with the highest reward and looks like the safest choice, yet it is exactly the scaffold that collapses on small models.
As shown in Figure~\ref{fig:dynamics}(b), under \react-only training the average number of search calls per trajectory decays to near zero within the first 30 steps.

For small models with initially limited retrieval capability, early-stage search queries fail to locate the relevant evidence, so retrieved passages contribute noise rather than useful signal; the model responds by progressively suppressing retrieval, which self-reinforces into a failure mode where the orchestration's core mechanism becomes inoperative.
While this sharpens direct-answer behavior on a narrow query distribution, it forecloses the development of tool-augmented reasoning strategies and ultimately constrains the upper bound on what the model can solve.

Under \morl, by contrast, the concurrent training signal from other orchestrations introduces an implicit prior toward productive tool use, encouraging the agent to explore search-augmented solution paths; as a result, tool-call frequency rises monotonically alongside accuracy, exhibiting the opposite trajectory.

\paragraph{Fault tolerance in \morl.}
Multi-orchestration training confers natural fault tolerance: even when one orchestration degrades, the rest keep supplying effective gradient signal; the reward dynamics (Figure~\ref{fig:ucb_dynamics}, Figure~\ref{fig:training_curves}) show \react entering highest ($\approx$0.2 at step~0), complex orchestrations starting near $\approx$0.02, then overtaking \react by about step~30.
Early-reward rankings are therefore unreliable proxies for long-term orchestration value: a degrading orchestration is compensated by the rest of the pool, which is what motivates D-MORL's adaptive down-weighting of degrading orchestrations without interrupting overall training progress.

\subsection{Generalization Analysis}
\label{sec:analysis_scaffold}

\begin{figure*}[t]
\centering
\includegraphics[width=\linewidth]{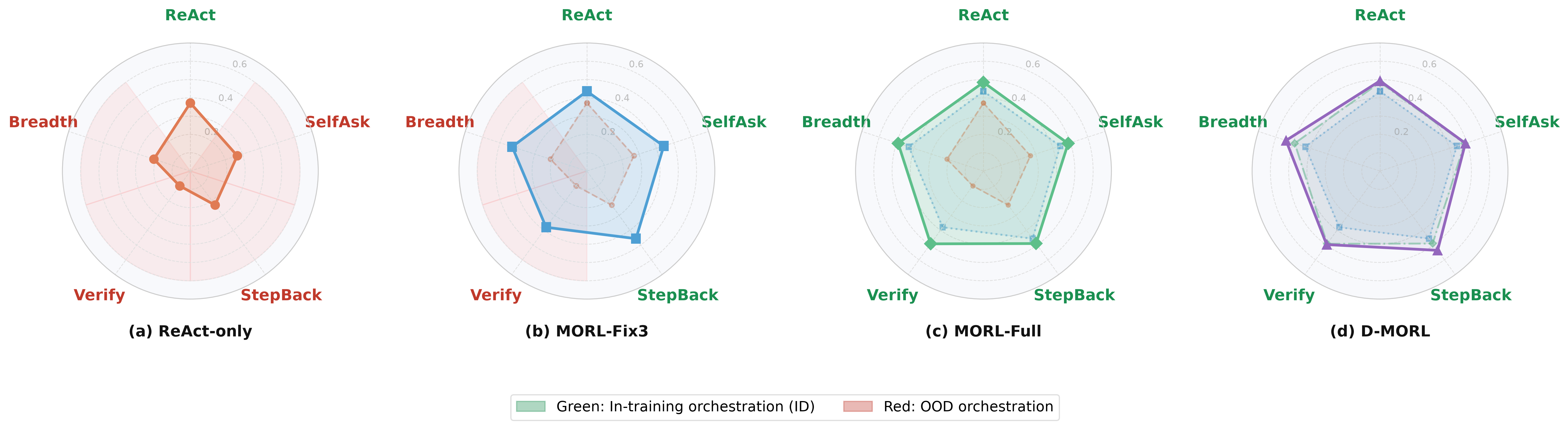}
\caption{Generalization profiles across orchestration types for four training configurations (Qwen2.5-3B-Ins, Search QA test set).
Each axis is a test-time orchestration; values are average EM.
Green labels indicate orchestrations seen during training; red labels and shaded sectors mark unseen (OOD) orchestrations.
The shadow in each panel repeats earlier configurations as a reference.}
\label{fig:radar}
\end{figure*}

MORL's benefits extend well beyond raising the average performance ceiling.
We observe two distinct dimensions of generalization: across task types and across orchestrations.
On the first, \morl improves most where it matters: the largest gains appear on OOD multi-hop benchmarks (e.g., $+5.7$ on MuSiQue and $+7.8$ on Bamboogle over GiGPO at 3B), indicating distributional generalization rather than in-distribution overfitting.
Orchestration diversity specifically strengthens compositional reasoning: each orchestration incentivizes a different chain of evidence aggregation during training, so the model acquires strategies that generalize across question types rather than overfitting to any single query distribution.

On the second, the radar profiles in Figure~\ref{fig:radar} show that single-orchestration training collapses on unseen test-time orchestrations, whereas even a compact diverse pool (Fix-3) already eliminates most of this collapse: on the two orchestrations that Fix-3 never trained on (\verify and \breadth), OOD accuracy jumps from 10.0 and 21.1 (\react-only) to 38.0 and 43.3 (Fix-3), substantially closing the gap toward \morl-Full's 49.2 and 49.1, and the full pool is near-uniform across all five test orchestrations.
The D-MORL panel makes the stronger point: routing the rollout budget toward the orchestrations that best fit the current policy capability does not merely preserve this near-uniform profile but lifts it, attaining the highest accuracy on every axis under the same total rollout budget.
D-MORL thus secures the global orchestration adaptability conferred by the full pool while concentrating compute on the orchestrations that are currently most productive, which is precisely why it outperforms \morl-Full under a matched rollout budget (\S\ref{sec:ucb_dynamics}).
The full cross-evaluation setting and per-axis numbers are deferred to Appendix~\ref{app:generalization}.

\subsection{D-UCB Scheduling Dynamics}
\label{sec:ucb_dynamics}

\begin{figure*}[t]
\centering
\includegraphics[width=\linewidth]{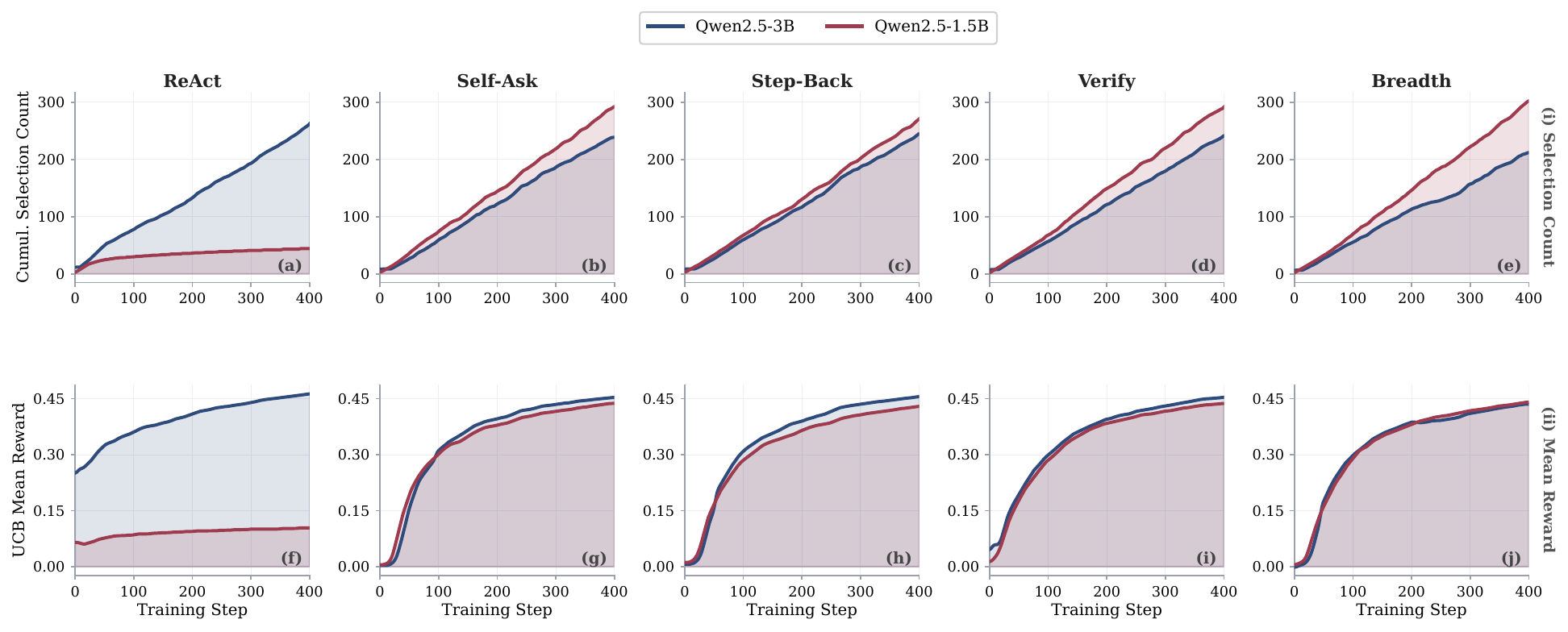}
\caption{D-UCB scheduling dynamics across five orchestrations (Search QA, Qwen2.5-\{3B,1.5B\}-Ins).
Row~(i), panels (a)--(e): cumulative selection count per orchestration over training steps for Qwen2.5-3B and Qwen2.5-1.5B.
Row~(ii), panels (f)--(j):discounted mean reward estimate $\tilde{\mu}_i(t)$ for each orchestration.
}
\label{fig:ucb_dynamics}
\end{figure*}

Figure~\ref{fig:ucb_dynamics} visualizes the D-UCB arm-selection counts and discounted reward estimates throughout training.

\paragraph{Adaptive orchestration scheduling.}
As shown in Figure~\ref{fig:ucb_dynamics}, different orchestrations exhibit different dynamics and ceilings, and D-UCB exploits these differences to concentrate the rollout budget on the arms that best fit the current training distribution. This serves as an effective filter: fast-growing or high-ceiling arms receive more budget exactly when they contribute most to the shared update, while low-reward arms are progressively de-emphasized without being permanently excluded.
The gains concentrate exactly where our analysis predicts: on the highest-drift OOD sets, D-\morl attains the best overall results (23.5 EM on MuSiQue at 3B, vs.\ 19.0 for uniform \morl), while the rollout-matched main-text comparison reinvests the savings from degraded arms into additional queries (Appendix~\ref{app:data_budget}).

\paragraph{Fault tolerance via D-UCB.}
D-UCB also detects orchestration degradation via the declining discounted reward estimate and down-weights the degraded arm while preserving its chance of recovery (details in Appendix~\ref{app:ducb_fault}).

\subsection{Ablation on Orchestrations}
\label{sec:ablation_pool}

\begin{table*}[ht]
\centering
\footnotesize
\setlength{\tabcolsep}{1.5pt}
\caption{Per-orchestration single-training vs.\ \morl joint training (Qwen2.5-3B-Ins, Search QA, EM \%). \morl (avg): mean of all orchestrations inference; \morl (best): oracle per-query best.}
\label{tab:ablation}
\begin{tabular*}{\textwidth}{@{\extracolsep{\fill}}l*{8}{c}@{}}
\toprule
\textbf{Method} & \textbf{NQ} & \textbf{TriviaQA} & \textbf{PopQA} & \textbf{HotpotQA} & \textbf{2Wiki} & \textbf{MuSiQue} & \textbf{Bamboogle} & \textbf{Avg} \\
\midrule
\react only     & 42.7 & 57.7 & 42.0 & 36.8 & 36.3 & 14.6 & 30.5 & 37.2 \\
\selfask only   & 41.3 & 58.8 & 41.2 & 40.6 & 40.1 & 14.3 & 30.2 & 38.1 \\
\stepback only  & 43.5 & 59.2 & 46.5 & 38.4 & 38.8 & 14.7 & 33.2 & 39.2 \\
\verify only    & 45.7 & 60.9 & 46.2 & 39.9 & 39.4 & 15.5 & 32.0 & 39.9 \\
\breadth only   & 43.1 & 61.2 & 43.8 & 38.5 & 39.5 & 15.1 & 31.3 & 38.9 \\
Best single     & 45.7 & 61.2 & 46.5 & 40.6 & 40.1 & 15.5 & 33.2 & 40.4 \\
\midrule
\morl (avg)     & 48.3 & 62.6 & 51.4 & 44.1 & 39.3 & 19.0 & 38.5 & 43.3 \\
\morl (best)    & \textbf{51.8} & \textbf{64.3} & \textbf{51.5} & \textbf{48.7} & \textbf{48.4} & \textbf{21.8} & \textbf{39.2} & \textbf{46.5} \\
\bottomrule
\end{tabular*}
\end{table*}

\paragraph{Do orchestrations carry different priors?}
The single-training results show that the best-performing orchestration varies across benchmarks: \verify performs best on NQ (45.7), \selfask on HotpotQA (40.6), \stepback on PopQA (46.5), and \breadth on TriviaQA (61.2). Thus, different orchestrations carry different procedural inductive biases and task affinities, rather than merely differing in name or surface format. Their training value is also contingent on the policy's current capability: an early leader may cap the long-run ceiling or even collapse, while a complex orchestration may pay off only once the policy can exploit it. These results provide the empirical motivation for tracking policy--orchestration compatibility during training rather than treating an initially strong orchestration as universally optimal.

Table~\ref{tab:ablation} contrasts two training paradigms: \emph{single-orchestration training} (each orchestration trained and evaluated in isolation) and \morl~\emph{joint training}, with inference reported both as the mean over five per-orchestration runs (\morl avg) and the per-query oracle optimum (\morl best, selecting the highest-scoring orchestration for each query).
This design fully decouples cross-orchestration knowledge transfer from inference-time orchestration selection, enabling the observed gains to be attributed directly to training configuration rather than inference-time ensemble effects.

\morl (avg) outperforms the Best Single baseline (40.4\%) by 2.9 points on average, with particularly notable gains on OOD benchmarks such as Bamboogle ($+5.3$), PopQA ($+4.9$), and MuSiQue ($+3.5$).
This margin is the crux of the transfer argument. If multi-orchestration training taught the policy nothing beyond \emph{which scaffold to pick at test time}, the best achievable result on any benchmark would be the score of the best singly trained orchestration on that benchmark, namely Best Single: test-time orchestration ensembling can select a pathway, but it cannot make any pathway itself better.
Exceeding Best Single by 2.9 points therefore rules out a purely selection-based explanation: had joint training left every pathway at or below its singly trained counterpart, the pathway average could not surpass the per-benchmark best of the singly trained runs.
A substantial part of the pool must therefore have grown stronger through joint training---a net-positive cross-orchestration transfer that a strict zero-sum hypothesis, under which gains on some pathways are offset by losses on others, cannot produce.
The oracle row sharpens the same point: \morl (best) reaches 46.5\%, 3.2 points above the five-pathway average, showing that strong behavior is distributed across pathways and queries rather than concentrated in a single dominant scaffold.
What enables this is the training-time curriculum: by keeping every orchestration active as a training environment and evolving their allocation as the policy's capability drifts, the curriculum routes gradient signal across scaffolds at exactly the stages when each becomes instructive, so the specialized inductive biases of, for example, \breadth's parallel exploration and \verify's multi-round verification are absorbed into the model's shared representations, improving its \react inference pathway, and vice versa.

\section{Discussion}
\label{sec:discussion}

\paragraph{Why does multi-orchestration work?}
We conjecture that orchestration diversity acts as \textit{implicit regularization}: by requiring the policy to succeed under multiple reasoning templates, \morl prevents the model from overfitting to a single format's surface patterns.
Different orchestrations produce complementary success/failure patterns on the same query: \react may find the first hop of a multi-hop question easily but then fail on synthesis, while \selfask decomposes the question explicitly and succeeds on a different subset.
These complementary gradient signals push the model toward representations that encode the \textit{task structure} rather than the orchestration format, improving OOD robustness.
This mirrors domain randomization in robot RL~\citep{tobin2017domain}: randomizing environment parameters forces the agent to learn policies that generalize beyond the training distribution.

\paragraph{Why does the curriculum help?}
The curriculum view adds a temporal dimension to this picture. As the policy's capability grows, the marginal training value of each orchestration shifts: scaffolds that are too easy early become uninformative, while decompositional scaffolds become productive only once the policy can operate them.
A constant curriculum cannot express this shift, so it either wastes budget on saturated arms or starves late bloomers of the rollouts they need at the moment they become useful.
Routing the budget with a discounted, exploration-preserving rule tracks the drift endogenously, and it does so without discontinuing any scaffold, which preserves the cross-orchestration transfer that joint training relies on.

\paragraph{Limitations.}
\morl's benefits are consistent across task domains (search, embodied navigation, shopping) and model sizes (3B, 7B), suggesting a general principle.
The current evaluation focuses on text-based benchmarks; extending \morl to multimodal agents, such as vision-language models operating over web screenshots or embodied environments, remains an open direction.
Additionally, all reported experiments use English-language datasets; whether the observed orchestration-diversity gains transfer uniformly to multilingual tasks is a question we leave to future work.

\section{Conclusion}
\label{sec:conclusion}

We have argued that an agent's orchestration is not a static design choice but a training-time optimization target, and that the right object to optimize is the curriculum over orchestrations.
Our experiments show that orchestration value drifts with policy capability, that static selection falls into the early-winner trap, and that a self-evolving curriculum driven by the policy's own reward stream recovers the lost value without destabilizing training.
As \morl with D-UCB routing, the framework improves OOD generalization across three domains and two scales, transfers inductive bias across scaffolds, and requires no external evaluator and no change to the reward function or the RL algorithm.
Our evaluation is limited to text-based, English-only benchmarks; multimodal agents and multilingual tasks are left to future work. Even so, the results suggest that how the curriculum over orchestrations evolves during training is as important a design axis as the orchestrations themselves.

\clearpage
\bibliography{references}

@inproceedings{selfinstruct2023,
  title={Self-Instruct: Aligning Language Models with Self-Generated Instructions},
  author={Wang, Yizhong and Kordi, Yeganeh and Mishra, Swaroop and Liu, Alisa and Smith, Noah A. and Khashabi, Daniel and Hajishirzi, Hannaneh},
  booktitle={Proceedings of the Annual Meeting of the Association for Computational Linguistics},
  year={2023},
  note={arXiv:2212.10560}
}

@article{agenttuning2023,
  title={{AgentTuning}: Enabling Generalized Agent Abilities for {LLMs}},
  author={Zeng, Aohan and Liu, Mingdao and Lu, Rui and Wang, Bowen and Liu, Xiao and Dong, Yuxiao and Tang, Jie},
  journal={arXiv preprint arXiv:2310.12823},
  year={2023}
}

@inproceedings{metagpt2023,
  title={{MetaGPT}: Meta Programming for a Multi-Agent Collaborative Framework},
  author={Hong, Sirui and Zhuge, Mingchen and Chen, Jiaqi and Zheng, Xiawu and Cheng, Yuheng and Zhang, Ceyao and Wang, Jinlin and Wang, Zili and Yau, Steven Ka Shing and Lin, Zijuan and others},
  booktitle={International Conference on Learning Representations},
  year={2024},
  note={arXiv:2308.00352}
}

@inproceedings{chatdev2023,
  title={{ChatDev}: Communicative Agents for Software Development},
  author={Qian, Chen and Liu, Wei and Liu, Hongzhang and Chen, Nuo and Dang, Yufan and Li, Jiahao and Yang, Cheng and Chen, Weize and Su, Yusheng and others},
  booktitle={Proceedings of the Annual Meeting of the Association for Computational Linguistics},
  year={2024},
  note={arXiv:2307.07924}
}

@article{autogen2023,
  title={{AutoGen}: Enabling Next-Gen {LLM} Applications via Multi-Agent Conversation},
  author={Wu, Qingyun and Bansal, Gagan and Zhang, Jieyu and Wu, Yiran and Li, Beibin and Zhu, Erkang and Jiang, Li and Zhang, Xiaoyun and Zhang, Shaokun and others},
  journal={arXiv preprint arXiv:2308.08155},
  year={2023}
}

@article{fireact2023,
  title={{FireAct}: Toward Language Agent Fine-tuning},
  author={Chen, Baian and Shu, Chang and Shareghi, Ehsan and Collier, Nigel and Narasimhan, Karthik and Yao, Shunyu},
  journal={arXiv preprint arXiv:2310.05915},
  year={2023}
}

@article{luffy2025,
  title={Learning to Reason under Off-Policy Guidance},
  author={Yan, Jianhao and Li, Yafu and Hu, Zican and Wang, Zhi and Cui, Ganqu and Qu, Xiaoye and Cheng, Yu and Zhang, Yue},
  journal={arXiv preprint arXiv:2504.14945},
  year={2025}
}

@article{garivier2011ucb,
  title={On Upper-Confidence Bound Policies for Switching Bandit Problems},
  author={Garivier, Aur{\'e}lien and Moulines, Eric},
  journal={Algorithmic Learning Theory (ALT)},
  pages={174--188},
  year={2011},
  publisher={Springer}
}

@article{shao2024deepseekmath,
  title={{DeepSeekMath}: Pushing the Limits of Mathematical Reasoning in Open Language Models},
  author={Shao, Zhihong and Wang, Peiyi and Zhu, Qihao and Xu, Runxin and Song, Junxiao and Bi, Xiao and Zhang, Haowei and Zhang, Mingchuan and Li, Y. K. and Wu, Y. and Guo, Daya},
  journal={arXiv preprint arXiv:2402.03300},
  year={2024}
}

@inproceedings{shridhar2020alfworld,
  title={{ALFWorld}: Aligning Text and Embodied Environments for Interactive Learning},
  author={Shridhar, Mohit and Yuan, Xingdi and C{\^o}t{\'e}, Marc-Alexandre and Bisk, Yonatan and Trischler, Adam and Hausknecht, Matthew},
  booktitle={International Conference on Learning Representations},
  year={2021}
}

@inproceedings{yao2023react,
  title={{ReAct}: Synergizing Reasoning and Acting in Language Models},
  author={Yao, Shunyu and Zhao, Jeffrey and Yu, Dian and Du, Nan and Shafran, Izhak and Narasimhan, Karthik and Cao, Yuan},
  booktitle={International Conference on Learning Representations},
  year={2023}
}

@inproceedings{press2023measuring,
  title={Measuring and Narrowing the Compositionality Gap in Language Models},
  author={Press, Ofir and Zhang, Muru and Min, Sewon and Schmidt, Ludwig and Smith, Noah A and Lewis, Mike},
  booktitle={Findings of the Association for Computational Linguistics: EMNLP 2023},
  year={2023}
}

@inproceedings{shinn2023reflexion,
  title={Reflexion: Language Agents with Verbal Reinforcement Learning},
  author={Shinn, Noah and Cassano, Federico and Gopinath, Ashwin and Narasimhan, Karthik and Yao, Shunyu},
  booktitle={Advances in Neural Information Processing Systems},
  year={2023}
}

@inproceedings{wang2023planandsolve,
  title={Plan-and-Solve Prompting: Improving Zero-Shot Chain-of-Thought Reasoning by Large Language Models},
  author={Wang, Lei and Xu, Wanyu and Lan, Yihuai and Hu, Zhiqiang and Lan, Yunshi and Lee, Roy Ka-Wei and Lim, Ee-Peng},
  booktitle={Proceedings of the 61st Annual Meeting of the Association for Computational Linguistics},
  year={2023}
}

@article{jin2025searchr1,
  title={{Search-R1}: Training {LLMs} to Reason and Leverage Search Engines with Reinforcement Learning},
  author={Jin, Bowen and Zeng, Hansi and Yue, Zhenrui and Yoon, Jinsung and Arik, Sercan and Wang, Dong and Zamani, Hamed and Han, Jiawei},
  journal={arXiv preprint arXiv:2503.09516},
  year={2025}
}

@article{chen2025research,
  title={{ReSearch}: Learning to Reason with Search for {LLMs} via Reinforcement Learning},
  author={Chen, Mingyang and Sun, Linzhuang and Li, Tianpeng and Sun, Haoze and others},
  journal={arXiv preprint arXiv:2503.19470},
  year={2025}
}

@inproceedings{dang2025evolving,
  title={Multi-Agent Collaboration via Evolving Orchestration},
  author={Dang, Yufan and others},
  booktitle={Advances in Neural Information Processing Systems},
  year={2025},
  note={arXiv:2505.19591}
}

@article{zhao2025expandsearch,
  title={Beyond the Limitation of a Single Query: Train your {LLM} for Query Expansion with Reinforcement Learning},
  author={Zhao, Shu and Yu, Tan and Xu, Anbang},
  journal={arXiv preprint arXiv:2510.10009},
  year={2025}
}

@inproceedings{zhang2025routerr1,
  title={{Router-R1}: Teaching {LLMs} Multi-Round Routing and Aggregation via Reinforcement Learning},
  author={Zhang, Haozhen and Feng, Tao and You, Jiaxuan},
  booktitle={Advances in Neural Information Processing Systems},
  year={2025},
  note={arXiv:2506.09033}
}

@article{hong2025mgrpo,
  title={Multi-Agent Deep Research: Training Multi-Agent Systems with {M-GRPO}},
  author={Hong, Haoyang and others},
  journal={arXiv preprint arXiv:2511.13288},
  year={2025}
}

@article{drmas2025,
  title={{Dr.~MAS}: Stable Reinforcement Learning for Multi-Agent {LLM} Systems},
  author={Feng, Lang and Zheng, Longtao and He, Shuo and Zhang, Fuxiang and An, Bo},
  journal={arXiv preprint arXiv:2602.08847},
  year={2026}
}

@article{gigpo2025,
  title={Group-in-Group Policy Optimization for {LLM} Agent Training},
  author={Feng, Lang and Xue, Zhenghai and Liu, Tingcong and An, Bo},
  journal={arXiv preprint arXiv:2505.10978},
  year={2025}
}

@article{sparl2025,
  title={{SPA-RL}: Reinforcing {LLM} Agents via Stepwise Progress Attribution},
  author={Wang, Hanlin and Leong, Chak Tou and Wang, Jiashuo and Wang, Jian and Li, Wenjie},
  journal={arXiv preprint arXiv:2505.20732},
  year={2025}
}

@article{zerosearch2025,
  title={{ZeroSearch}: Incentivize the Search Capability of {LLMs} without Searching},
  author={Sun, Hao and Qiao, Zile and Guo, Jiayan and Fan, Xuanbo and Hou, Yingyan and Jiang, Yong and Xie, Pengjun and Zhang, Yan and Huang, Fei and Zhou, Jingren},
  journal={arXiv preprint arXiv:2505.04588},
  year={2025}
}

@article{navgrpo2025,
  title={Trajectory-Diversity-Driven Robust Vision-and-Language Navigation},
  author={Li, Jiangyang and Wan, Cong and Dong, SongLin and Ding, Chenhao and Wang, Qiang and Ma, Zhiheng and Gong, Yihong},
  journal={arXiv preprint arXiv:2603.15370},
  year={2026}
}

@inproceedings{yao2022webshop,
  title={{WebShop}: Towards Scalable Real-World Web Interaction with Grounded Language Agents},
  author={Yao, Shunyu and Chen, Howard and Yang, John and Narasimhan, Karthik},
  booktitle={Advances in Neural Information Processing Systems},
  year={2022}
}

@inproceedings{li2024bird,
  title={Can {LLM} Already Serve as a Database Interface? A Big Bench for Large-Scale Database Grounded Text-to-{SQL}s},
  author={Li, Jinyang and Hui, Binyuan and Qu, Ge and Yang, Jiaxi and Li, Binhua and Li, Bowen and Wang, Bailin and Qin, Bowen and Geng, Ruiying and Huo, Nan and others},
  booktitle={Advances in Neural Information Processing Systems},
  year={2023}
}

@article{kwiatkowski2019nq,
  title={Natural Questions: A Benchmark for Question Answering Research},
  author={Kwiatkowski, Tom and Palomaki, Jennimaria and Redfield, Olivia and Collins, Michael and Parikh, Ankur and Alberti, Chris and Epstein, Danielle and Polosukhin, Illia and Devlin, Jacob and Lee, Kenton and others},
  journal={Transactions of the Association for Computational Linguistics},
  volume={7},
  pages={453--466},
  year={2019}
}

@inproceedings{yang2018hotpotqa,
  title={{HotpotQA}: A Dataset for Diverse, Explainable Multi-hop Question Answering},
  author={Yang, Zhilin and Qi, Peng and Zhang, Saizheng and Bengio, Yoshua and Cohen, William W and Salakhutdinov, Ruslan and Manning, Christopher D},
  booktitle={Proceedings of the 2018 Conference on Empirical Methods in Natural Language Processing},
  year={2018}
}

@inproceedings{joshi2017triviaqa,
  title={{TriviaQA}: A Large Scale Distantly Supervised Challenge Dataset for Reading Comprehension},
  author={Joshi, Mandar and Choi, Eunsol and Weld, Daniel and Zettlemoyer, Luke},
  booktitle={Proceedings of the 55th Annual Meeting of the Association for Computational Linguistics},
  year={2017}
}

@inproceedings{mallen2023popqa,
  title={When Not to Trust Language Models: Investigating Effectiveness of Parametric and Non-Parametric Memories},
  author={Mallen, Alex and Asai, Akari and Zhong, Victor and Das, Rajarshi and Khashabi, Daniel and Hajishirzi, Hannaneh},
  booktitle={Proceedings of the 61st Annual Meeting of the Association for Computational Linguistics},
  year={2023}
}

@inproceedings{ho20222wiki,
  title={Constructing A Multi-hop {QA} Dataset for Comprehensive Evaluation of Reasoning Steps},
  author={Ho, Xanh and Duong Nguyen, Anh-Khoa and Sugawara, Saku and Aizawa, Akiko},
  booktitle={Proceedings of the 28th International Conference on Computational Linguistics},
  year={2020}
}

@article{trivedi2022musique,
  title={{MuSiQue}: Multihop Questions via Single-hop Question Composition},
  author={Trivedi, Harsh and Balasubramanian, Niranjan and Khot, Tushar and Sabharwal, Ashish},
  journal={Transactions of the Association for Computational Linguistics},
  year={2022}
}

@article{guo2025deepseekr1,
  title={{DeepSeek-R1}: Incentivizing Reasoning Capability in {LLMs} via Reinforcement Learning},
  author={Guo, Daya and Yang, Dejian and Zhang, Haowei and Song, Junxiao and Wang, Peiyi and Zhu, Qihao and Xu, Runxin and Zhang, Ruoyu and Ma, Shirong and others},
  journal={arXiv preprint arXiv:2501.12948},
  year={2025}
}

@inproceedings{tobin2017domain,
  title={Domain Randomization for Transferring Deep Neural Networks from Simulation to the Real World},
  author={Tobin, Josh and Fong, Rachel and Ray, Alex and Schneider, Jonas and Zaremba, Wojciech and Abbeel, Pieter},
  booktitle={IEEE/RSJ International Conference on Intelligent Robots and Systems},
  year={2017}
}

@inproceedings{longpre2023datamixing,
  title={The Flan Collection: Designing Data and Methods for Effective Instruction Tuning},
  author={Longpre, Shayne and Hou, Le and Vu, Tu and Webson, Albert and Chung, Hyung Won and Tay, Yi and Zhou, Denny and Le, Quoc V and Zoph, Barret and Wei, Jason and others},
  booktitle={Proceedings of the 40th International Conference on Machine Learning},
  year={2023}
}

@article{stepsearch2025,
  title={{StepSearch}: Igniting {LLMs} Search Ability via Step-Wise Proximal Policy Optimization},
  author={Wang, Ziliang and Zheng, Xuhui and An, Kang and Ouyang, Cijun and Cai, Jialu and Wang, Yuhang and Wu, Yichao},
  journal={arXiv preprint arXiv:2505.15107},
  year={2025}
}

@inproceedings{chen2021evaluating,
  title={Evaluating Large Language Models Trained on Code},
  author={Chen, Mark and Tworek, Jerry and Jun, Heewoo and Yuan, Qiming and Pinto, Henrique Ponde de Oliveira and Kaplan, Jared and Edwards, Harri and Burda, Yuri and Joseph, Nicholas and Brockman, Greg and others},
  booktitle={arXiv preprint arXiv:2107.03374},
  year={2021}
}

@article{lightman2023lets,
  title={Let's Verify Step by Step},
  author={Lightman, Hunter and Kosaraju, Vineet and Burda, Yura and Edwards, Harri and Baker, Bowen and Lee, Teddy and Leike, Jan and Schulman, John and Sutskever, Ilya and Cobbe, Karl},
  journal={arXiv preprint arXiv:2305.20050},
  year={2023}
}

@article{snell2024scaling,
  title={Scaling {LLM} Test-Time Compute Optimally can be More Effective than Scaling Model Parameters},
  author={Snell, Charlie and Lee, Jaehoon and Xu, Kelvin and Kumar, Aviral},
  journal={arXiv preprint arXiv:2408.03314},
  year={2024}
}

@article{zhang2025aflow,
  title={{AFlow}: Automating Agentic Workflow Generation},
  author={Zhang, Jiayi and Xiang, Jinyu and Yu, Zhaoyang and Teng, Fengwei and Chen, Xionghui and others},
  journal={arXiv preprint arXiv:2410.10762},
  year={2024}
}

@article{hu2024adas,
  title={Automated Design of Agentic Systems},
  author={Hu, Shengran and Lu, Cong and Clune, Jeff},
  journal={arXiv preprint arXiv:2408.08435},
  year={2024}
}

@article{shang2024agentsquare,
  title={{AgentSquare}: Automatic {LLM} Agent Search in Modular Design Space},
  author={Shang, Yu and Li, Yu and Zhao, Keyu and others},
  journal={arXiv preprint arXiv:2410.06153},
  year={2024}
}

@article{zhang2025dgm,
  title={Darwin {G\"odel} Machine: Open-Ended Evolution of Self-Improving Agents},
  author={Zhang, Jenny and Hu, Shengran and Lu, Cong and Lange, Robert and Clune, Jeff},
  journal={arXiv preprint arXiv:2505.22954},
  year={2025}
}

@article{hebbar2026sia,
  title={{SIA}: Self Improving {AI} with Harness \& Weight Updates},
  author={Hebbar, Prannay and Manawat, Yogendra and others},
  journal={arXiv preprint arXiv:2605.27276},
  year={2026}
}

@article{gao2025selfevolving,
  title={A Survey of Self-Evolving Agents: What, When, How, and Where to Evolve on the Path to Artificial Super Intelligence},
  author={Gao, Huan-ang and others},
  journal={arXiv preprint arXiv:2507.21046},
  year={2025}
}

@article{shi2026pats,
  title={{PATS}: Policy-Aware Training Scaffolding for Agentic Reinforcement Learning},
  author={Shi, Yipeng and others},
  journal={arXiv preprint arXiv:2607.21419},
  year={2026}
}

@inproceedings{bengio2009curriculum,
  title={Curriculum Learning},
  author={Bengio, Yoshua and Louradour, J{\'e}r{\^o}me and Collobert, Ronan and Weston, Jason},
  booktitle={Proceedings of the 26th International Conference on Machine Learning (ICML)},
  pages={41--48},
  year={2009}
}

@inproceedings{kumar2010selfpaced,
  title={Self-Paced Learning for Latent Variable Models},
  author={Kumar, M. Pawan and Packer, Benjamin and Koller, Daphne},
  booktitle={Advances in Neural Information Processing Systems (NeurIPS)},
  pages={1189--1197},
  year={2010}
}

@misc{AOrchestra2026,
  title = {{AOrchestra}: Automating Sub-Agent Creation for Agentic Orchestration},
  author = {Ruan, Jianhao and Xu, Zhihao and Peng, Yiran and Ren, Fashen and Yu, Zhaoyang and Liang, Xinbing and Xiang, Jinyu and Chen, Yongru and Liu, Bang and Wu, Chenglin and Luo, Yuyu and Zhang, Jiayi},
  year = {2026},
  eprint = {2602.03786},
  archivePrefix = {arXiv},
  url = {https://arxiv.org/abs/2602.03786}
}

@inproceedings{AgentFlow2026,
  title = {In-the-Flow Agentic System Optimization for Effective Planning and Tool Use},
  author = {Li, Zhuofeng and Zhang, Haoxiang and Han, Seungju and Liu, Sheng and Xie, Jianwen and Zhang, Yu and Choi, Yejin and Zou, James and Lu, Pan},
  booktitle = {International Conference on Learning Representations},
  year = {2026},
  eprint = {2510.05592},
  archivePrefix = {arXiv},
  url = {https://arxiv.org/abs/2510.05592}
}
\bibliographystyle{plainnat}

\clearpage
\appendix
\section{Dataset Details}
\label{app:datasets}

We evaluate \morl on nine benchmarks spanning three agent task domains.
The suite covers single-hop factoid QA, multi-hop compositional reasoning, embodied household planning, and e-commerce navigation, collectively testing retrieval quality, compositional reasoning, long-horizon planning, and goal-conditioned decision-making.

\subsection{Search QA}

We train on NQ and HotpotQA (in-distribution) and evaluate on all seven benchmarks below, covering single-hop factoid recall (NQ, TriviaQA, PopQA) and multi-hop compositional reasoning (HotpotQA, 2WikiMultiHopQA, MuSiQue, Bamboogle).

\paragraph{Natural Questions (NQ)~\citep{kwiatkowski2019nq}.}
NQ consists of 307,373 real Google Search queries paired with Wikipedia evidence in the open-domain setting; we use 79,168 training examples following~\citet{jin2025searchr1} (\textbf{ID}).

\paragraph{TriviaQA~\citep{joshi2017triviaqa}.}
TriviaQA provides 95,000 trivia-style QA pairs with independently gathered web and Wikipedia evidence spanning diverse topics (\textbf{OOD}).

\paragraph{PopQA~\citep{mallen2023popqa}.}
PopQA covers 14,267 questions over Wikidata entities across the full popularity spectrum, testing retrieval on rare entities that parametric memory cannot reliably answer; we use the full test set (\textbf{OOD}).

\paragraph{HotpotQA~\citep{yang2018hotpotqa}.}
HotpotQA requires two-hop reasoning over Wikipedia paragraphs (full-wiki open-domain setting); we use 90,447 training examples (\textbf{ID}).

\paragraph{2WikiMultiHopQA~\citep{ho20222wiki}.}
2WikiMultiHopQA contains 192,606 multi-hop questions across four structural patterns (bridge, comparison, inference, compositional) requiring genuine cross-document reasoning; we evaluate on the 12,576-example dev set (\textbf{OOD}).

\paragraph{MuSiQue~\citep{trivedi2022musique}.}
MuSiQue builds 2--4 hop questions from composed single-hop sub-questions with hard-negative distractors, making it the hardest benchmark in our suite; we evaluate on the 2,417-example test set (\textbf{OOD}).

\paragraph{Bamboogle~\citep{press2023measuring}.}
Bamboogle is a 125-question adversarial set of two-hop questions targeting shortcut failures; each is answerable with two targeted searches but routinely missed by parametric memory (\textbf{OOD}).

\subsection{Embodied Planning: ALFWorld}

ALFWorld~\citep{shridhar2020alfworld} is a text-based embodied environment built on ALFRED and the TextWorld engine: each ALFRED scene is described in PDDL and automatically transcribed into an equivalent text game, so policies learned in text space transfer to embodied execution in AI2-THOR.
The benchmark spans six household task types: \textbf{Pick \& Place} (find an object and place it, 790 train episodes), \textbf{Examine in Light} (examine an object under a desklamp, 308), \textbf{Clean \& Place} (wash before placing, 650), \textbf{Heat \& Place} (microwave before placing, 459), \textbf{Cool \& Place} (refrigerate before placing, 533), and \textbf{Pick Two \& Place} (place two objects of the same type, 813); all but the first two require an intermediate cleaning, heating, or cooling interaction, totaling 3,553 training episodes.
The agent receives only goal-level natural-language instructions (e.g., ``clean the mug and put it on the coffee table'') and must navigate rooms and operate objects through grounded commands (\texttt{go to}, \texttt{take from}, \texttt{put in}, \texttt{open}, \texttt{clean}/\texttt{heat}/\texttt{cool}); episodes are capped at 50 steps and expert trajectories often exceed ten object interactions, making the benchmark a difficult test of long-horizon planning and commonsense reasoning.

\subsection{E-Commerce Navigation: WebShop}

WebShop~\citep{yao2022webshop} is an interactive e-commerce environment grounded in the real Amazon website, with \textbf{1.18 million} real products and \textbf{12,087} crowd-sourced natural-language purchase instructions.
It is modeled as a POMDP over four page types (search, results, item, and item-detail pages), and the agent interacts through only two high-level actions, \texttt{search[query]} and \texttt{click[button]}.
Each instruction specifies a product category with attribute and price constraints; the reward $r \in [0,1]$ is computed automatically from attribute, option, price, and product-type matching, and the success rate is the fraction of episodes with reward 1.
The agent must formulate search queries, compare candidates, inspect attribute details, and select the correct options (e.g., color, size); option selection, rather than product search, is the most common failure point.
We evaluate on the standard 500-instruction test set.

\section{Implementation Details}
\label{app:implementation}

\subsection{Orchestration Pool}

\begin{finalgroup}
\label{app:orchestration_representation}
\paragraph{Logical representation and information flow.}
Informed by prior abstractions of agent orchestration and multi-module reinforcement learning, such as AOrchestra~\citep{AOrchestra2026} and AgentFlow~\citep{AgentFlow2026}, we use (\textit{SystemPrompt}, \textit{FormatSpec}, \textit{InteractionPattern}) as a logical description of an orchestration, rather than a particular serialization or code format. An agent workflow, loop, or multi-agent task proceeds through organized stages; for example, Reflexion~\citep{shinn2023reflexion} follows an act--evaluate--reflect--retry loop: the actor takes actions based on the task and current observations, and the evaluator returns feedback such as task success. After failure, the self-reflection module summarizes the trajectory and feedback into verbal reflection retained in memory; the next actor attempt incorporates this reflection together with the task and observations into its context. The loop stops on success or at the attempt limit. Role instructions, message structures, and the failure branch transferring reflection into the next attempt illustrate the triple's description of roles, interfaces, and control and information flow. \textit{SystemPrompt} specifies roles, goals, and tool and task constraints; \textit{FormatSpec} specifies the structure of inter-stage messages, tool calls, and returned information; \textit{InteractionPattern} describes control flow and information flow: the order or repetition of stages, how their outputs are passed on, and how that information influences subsequent decisions. In our Search QA pool, these patterns are realized through the different reasoning scaffolds in Table~\ref{tab:orch_summary}, using a common tool interface.
\end{finalgroup}

As a concrete example, Table~\ref{tab:orch_summary} shows the five orchestrations used in our Search QA experiments.
All five share the same action interface (\texttt{<search>}/\texttt{<answer>}) and reward signal; they differ in the \emph{reasoning scaffold} encoded in the system prompt, i.e., the cognitive strategy the model is instructed to follow when decomposing the question and issuing search queries.
\begin{table*}[ht]
\centering
\small
\setlength{\tabcolsep}{3pt}
\caption{Overview of the five orchestrations in $\pool$. All share the same tool interface; differences lie entirely in the reasoning structure imposed by the system prompt.}
\label{tab:orch_summary}
\begin{tabular}{llp{6.5cm}}
\toprule
\textbf{Name} & \textbf{Reasoning Structure} & \textbf{Inductive Bias / Primary Use Case} \\
\midrule
\react        & Think $\to$ Act $\to$ Obs (loop)         & General retrieval; linear single-hop reasoning; closest to the base model's pre-training format \\
\selfask      & Sub-Q $\to$ search $\to$ ans (chain)      & Compositional multi-hop; explicit sub-question decomposition before retrieval \\
\stepback     & Abstract search $\to$ specific search     & Background-first reasoning; entity disambiguation; abstraction before specialization \\
\verify       & Search $\to$ consistency check $\to$ ans  & Conflicting-evidence resolution; verifies consistency across retrieved passages before committing \\
\breadth      & Multi-query fan-out $\to$ synthesis        & Broad parallel coverage; issues 2--3 queries across different facets; robust to ambiguous queries \\
\bottomrule
\end{tabular}
\end{table*}

\subsection{System Prompt Templates}

Below are the base system prompts used in each task domain.

\medskip
\noindent\textbf{Search QA}:

\begin{tcolorbox}[breakable, enhanced, colback=gray!4, colframe=black!25,
  boxrule=0.4pt, arc=1.5pt, left=6pt, right=6pt, top=4pt, bottom=4pt,
  before upper={\setlength{\parindent}{0pt}\setlength{\parskip}{4pt}},
  fontupper=\footnotesize\ttfamily]
You are an expert agent tasked with answering the given question step-by-step.
Your question: \{task\_description\}

Prior to this step, you have already taken \{step\_count\} step(s).
Below is the interaction history where <search> </search> wrapped your past
search queries and <information> </information> wrapped the corresponding
search results returned by the external search engine. History:
\{memory\_context\}

Now it's your turn to respond for the current step.
You should first conduct reasoning process. This process MUST be enclosed
within <think> </think> tags.
After completing your reasoning, choose only one of the following actions
(do not perform both):
(1) If you find you lack some knowledge, you can call a search engine to get
more external information using format: <search> your query </search>.
(2) If you have enough knowledge to answer the question confidently, provide
your final answer within <answer> </answer> tags, without detailed
illustrations. For example, <answer>Beijing</answer>.
\end{tcolorbox}

\medskip
\noindent\textbf{ALFWorld}:

\begin{tcolorbox}[breakable, enhanced, colback=gray!4, colframe=black!25,
  boxrule=0.4pt, arc=1.5pt, left=6pt, right=6pt, top=4pt, bottom=4pt,
  before upper={\setlength{\parindent}{0pt}\setlength{\parskip}{4pt}},
  fontupper=\footnotesize\ttfamily]
You are an expert agent operating in the ALFRED Embodied Environment.
Your task is to: \{task\_description\}

Prior to this step, you have already taken \{step\_count\} step(s).
Below are the most recent \{history\_length\} observations and the
corresponding actions you took: \{action\_history\}

You are now at step \{current\_step\} and your current observation is:
\{current\_observation\}

Your admissible actions of the current situation are: [\{admissible\_actions\}].

Now it's your turn to take an action.
You should first reason step-by-step about the current situation.
This reasoning process MUST be enclosed within <think> </think> tags.
Once you've finished your reasoning, you should choose an admissible action
for current step and present it within <action> </action> tags.
\end{tcolorbox}

\medskip
\noindent\textbf{WebShop}:

\begin{tcolorbox}[breakable, enhanced, colback=gray!4, colframe=black!25,
  boxrule=0.4pt, arc=1.5pt, left=6pt, right=6pt, top=4pt, bottom=4pt,
  before upper={\setlength{\parindent}{0pt}\setlength{\parskip}{4pt}},
  fontupper=\footnotesize\ttfamily]
You are an expert autonomous agent operating in the WebShop e-commerce environment.
Your task is to: \{task\_description\}.

Prior to this step, you have already taken \{step\_count\} step(s).
Below are the most recent \{history\_length\} observations and the
corresponding actions you took: \{action\_history\}

You are now at step \{current\_step\} and your current observation is:
\{current\_observation\}.

Your admissible actions of the current situation are:
[\{available\_actions\}].

Now it's your turn to take one action for the current step.
You should first reason step-by-step about the current situation, then think
carefully which admissible action best advances the shopping goal.
This reasoning process MUST be enclosed within <think> </think> tags.
Once you've finished your reasoning, you should choose an admissible action
for current step and present it within <action> </action> tags.
\end{tcolorbox}

\section{MORL Training Algorithm}
\label{app:algorithm}

The complete MORL training procedure is presented in Algorithm~\ref{alg:morl}.
At each step, the policy generates $N$ independent rollouts under every orchestration $\orch_i \in \pool$, computes per-group normalized advantages, and accumulates a joint gradient update.

\begin{algorithm}[ht]
\caption{Multi-Orchestration Reinforcement Learning (MORL)}
\label{alg:morl}
\begin{algorithmic}[1]
\REQUIRE Policy $\policy$ with parameters $\theta$; orchestration pool $\pool = \{\orch_1,\ldots,\orch_M\}$;
         training dataset $\mathcal{D}$; rollout group size $N$; learning rate $\eta$
\FOR{each training step}
    \STATE Sample a mini-batch of queries $\{\query_j\}$ from $\mathcal{D}$
    \FOR{each query $\query_j$ \textbf{and} each orchestration $\orch_i \in \pool$}
        \STATE Sample $N$ trajectories: $\{\traj_{i,n}\}_{n=1}^{N} \sim \policy(\cdot \mid \query_j, \orch_i)$
        \STATE Compute rewards $\reward(\traj_{i,n}) = \reward_{\mathrm{correct}}(\traj_{i,n}) + \lambda\,\reward_{\mathrm{format}}(\traj_{i,n})$
        \STATE Compute group statistics: $\mu_{j,i} = \frac{1}{N}\sum_n \reward(\traj_{i,n})$,\quad $\sigma_{j,i} = \mathrm{std}\{\reward(\traj_{i,n})\}$
        \STATE Compute advantages: $\adv_{i,n} = \bigl(\reward(\traj_{i,n}) - \mu_{j,i}\bigr) / \sigma_{j,i}$
    \ENDFOR
    \STATE Accumulate the KL-regularized gradient: $g \mathrel{+}= \sum_{i=1}^{M}\sum_{n=1}^{N} \adv_{i,n}\,\nabla_\theta\log\policy(\traj_{i,n}\mid\query_j,\orch_i) \;-\; \beta\,\nabla_\theta D_{\mathrm{KL}}(\policy \,\|\, \pi_{\mathrm{ref}})$
    \STATE Update parameters: $\theta \leftarrow \theta + \eta\, g$
\ENDFOR
\end{algorithmic}
\end{algorithm}

\section{Hyperparameter Details}
\label{app:hyperparams}

All experiments are optimized with AdamW at learning rate $1\times10^{-6}$. 
The KL loss coefficient is $0.01$. 
The format reward weight is $\lambda=0.1$ and the generation temperature is 1.0 for training.
Maximum prompt and response lengths are 6{,}000 and 4096 tokens for Search QA and ALFWorld, and 4{,}096 and 4096 tokens for WebShop.
Per episode, the agent is allotted at most 4 search steps with the retriever returning the top-3 passages per query (Search QA), at most 30 grounded actions (ALFWorld), and at most 15 navigation steps (WebShop).
Training runs for at most 500 gradient steps for Search QA and 300 steps for ALFWorld and WebShop.

We set the D-UCB discount factor following the slow-drift recommendation of~\citet{garivier2011ucb},
$\gamma^* = 1 - \frac{1}{\sqrt{T}}$,
where $T$ is the total training horizon; for $T = 500$ steps this gives $\gamma^* \approx 0.955$.
The D-UCB exploration coefficient is $\alpha = 1.0$.

\section{Curriculum Analysis}
\label{app:curriculum}

\subsection{Data-Budget-Matched Comparison}
\label{app:data_budget}

Tables~\ref{tab:data_budget} and~\ref{tab:data_budget_other} report the data-budget counterpart of the main-text comparison.
Here every method is trained on the same data samples with the same rollout group size, so total compute grows with the number of rollout groups derived per sample; the main-text comparison instead gives every method the same total rollout budget (the same number of trajectories per query) and lets D-\morl reinvest the rollouts that uniform allocation spends on degraded arms into additional queries.

\Needspace{330pt}
\begin{wraptable}{r}{0.53\linewidth}
\vspace{-1em}
\centering
\footnotesize
\setlength{\tabcolsep}{3pt}
\caption{Data-budget-matched comparison on ALFWorld and WebShop (success rate \%). All methods are trained on the same data samples with the same rollout group size. Best per column in \textbf{bold}; second-best \underline{underlined}.}
\label{tab:data_budget_other}
\begin{tabular}{lcc}
\toprule
\textbf{Method} & \textbf{ALFWorld$\uparrow$} & \textbf{WebShop$\uparrow$} \\
\midrule
\multicolumn{3}{l}{\textbf{Qwen2.5-1.5B-Ins}} \\
\multicolumn{3}{l}{\quad\textit{Single-Orchestration RL}} \\
\quad \react                      & 2.5          & 9.3          \\
\quad\quad +~RL                   & 76.1         & 67.1          \\
\quad Reflexion                   & 0.8          & 2.1          \\
\quad\quad +~RL                   & 80.8         & 63.2          \\
\quad Plan-and-Exec               & 1.7          & 3.4          \\
\quad\quad +~RL                   & 81.9         & 65.4          \\
\noalign{\vskip 3pt}\hdashline\noalign{\vskip 3pt}
\quad \textbf{\morl (Ours)}       & \textbf{86.2} & \textbf{76.6} \\
\quad \textbf{D-\morl (Ours)} & \underline{85.5} & \underline{75.2} \\
\midrule
\multicolumn{3}{l}{\textbf{Qwen2.5-7B-Ins}} \\
\multicolumn{3}{l}{\quad\textit{Single-Orchestration RL}} \\
\quad \react                      & 14.3         & 19.2          \\
\quad\quad +~RL                   & 82.5         & 71.5          \\
\quad Reflexion                   & 5.6          & 8.4           \\
\quad\quad +~RL                   & 87.6         & 69.3          \\
\quad Plan-and-Exec               & 9.8          & 11.2          \\
\quad\quad +~RL                   & 86.4         & 70.7          \\
\noalign{\vskip 3pt}\hdashline\noalign{\vskip 3pt}
\quad \textbf{\morl (Ours)}       & \textbf{91.7} & \textbf{79.3} \\
\quad \textbf{D-\morl (Ours)} & \underline{91.0} & \underline{78.6} \\
\bottomrule
\end{tabular}
\vspace{-0.8em}
\end{wraptable}

The two matchings tell a consistent story: joint multi-orchestration training dominates under equal data, in part because it derives more rollout groups, and therefore more compute, per data sample; this multiplicity also substantially diversifies the training distribution and raises the ceiling of single-orchestration RL: each orchestration contributes complementary success and failure patterns on the same query, and joint training lets these patterns transfer across scaffolds (for example, the gradient signal from \breadth's parallel exploration and \verify's multi-round verification improves the model's \react inference pathway, and vice versa; the pool ablation in Section~\ref{sec:ablation_pool} shows joint training exceeding the best singly trained orchestration by 2.9 points on average); meanwhile, the concurrent training signal from other orchestrations acts as an implicit prior toward productive tool use, keeping the core retrieval mechanism from atrophying.
Evolving the curriculum then turns that dominance into an outright lead under equal compute.
The data-budget comparison also quantifies the efficiency of the D-UCB variant: by concentrating rollouts on the top-scoring arms, D-\morl uses only about three fifths of the compute of uniform \morl per training step, yet stays within one EM point of uniform \morl on average (42.7 vs.\ 43.3 at 3B; 48.8 vs.\ 49.5 at 7B).
In the compute-matched main-text comparison, reinvesting these savings into additional queries is exactly what turns near-parity into a lead.

\begin{table*}[!htb]
\centering
\footnotesize
\setlength{\tabcolsep}{1.5pt}
\caption{Data-budget-matched comparison on Search QA (EM \%). All methods are trained on the same data samples with the same rollout group size (equal data budget); methods differ in how many rollout groups they derive per sample. The rollout-count-matched comparison (equal total trajectories per query) is the main-text Table~\ref{tab:main_searchqa}. $^{*}$: ID; $^{\dagger}$: OOD. Best per column in \textbf{bold}; second-best \underline{underlined}.}
\label{tab:data_budget}
\begin{tabular*}{\textwidth}{@{\extracolsep{\fill}}l*{8}{c}@{}}
\toprule
\textbf{Method} & \textbf{NQ}$^{*}$ & \textbf{TriviaQA}$^{\dagger}$ & \textbf{PopQA}$^{\dagger}$ & \textbf{HotpotQA}$^{*}$ & \textbf{2Wiki}$^{\dagger}$ & \textbf{MuSiQue}$^{\dagger}$ & \textbf{Bamboogle}$^{\dagger}$ & \textbf{Avg} \\
\midrule
\multicolumn{9}{l}{\textbf{Qwen2.5-3B-Ins}} \\
\multicolumn{9}{l}{\quad\textit{Single-Orchestration RL}} \\
\quad \react                        & 14.9 & 30.3 & 14.5 & 26.9 & 22.2 &  7.8 & 14.9 & 18.8 \\
\quad\quad +~RL                     & 42.7 & 57.7 & 42.0 & 36.8 & 36.3 & 14.6 & 30.5 & 37.2 \\
\quad Reflexion                     &  0.0 &  3.2 &  0.0 &  3.2 &  1.6 &  0.8 &  5.7 &  2.1 \\
\quad\quad +~RL                     & 43.6 & 50.9 & 40.2 & 37.0 & 35.2 & 13.6 & 28.8 & 35.6 \\
\quad Plan-and-Exec                 &  0.0 &  0.0 &  0.0 &  0.8 &  0.0 &  0.8 &  1.6 &  0.5 \\
\quad\quad +~RL                     & 43.2 & 53.8 & 45.4 & 36.7 & 37.2 & 15.0 & 33.6 & 37.8 \\
\noalign{\vskip 3pt}\hdashline\noalign{\vskip 3pt}
\quad \textbf{\morl (Ours)}         & \textbf{48.3} & \textbf{62.6} & \textbf{51.4} & \underline{44.1} & \textbf{39.3} & \underline{19.0} & \textbf{38.5} & \textbf{43.3} \\
\quad \textbf{D-\morl (Ours)}   & \underline{46.3} & \underline{59.6} & \underline{47.2} & \textbf{44.6} & \underline{39.3} & \textbf{24.1} & \underline{38.0} & \underline{42.7} \\
\midrule
\multicolumn{9}{l}{\textbf{Qwen2.5-7B-Ins}} \\
\multicolumn{9}{l}{\quad\textit{Single-Orchestration RL}} \\
\quad \react                        & 14.7 & 32.2 & 11.3 & 24.6 & 24.9 & 13.8 & 20.5 & 20.3 \\
\quad\quad +~RL                     & 45.3 & 63.5 & 45.2 & 41.0 & 42.5 & 17.8 & 33.8 & 41.3 \\
\quad Reflexion                     &  0.0 &  0.9 &  0.0 &  0.0 &  0.9 &  0.0 &  0.0 &  0.3 \\
\quad\quad +~RL                     & 43.8 & 57.0 & 43.5 & 39.2 & 40.2 & 16.4 & 33.5 & 39.1 \\
\quad Plan-and-Exec                 &  0.5 &  1.0 &  0.0 &  1.1 &  0.6 &  0.0 &  0.8 &  0.6 \\
\quad\quad +~RL                     & 34.3 & 54.0 & 46.0 & 45.2 & 49.7 & 30.4 & 34.1 & 42.0 \\
\noalign{\vskip 3pt}\hdashline\noalign{\vskip 3pt}
\quad \textbf{\morl (Ours)}         & \textbf{49.3} & \textbf{65.7} & \textbf{52.6} & \underline{54.5} & \underline{51.4} & \textbf{32.5} & \textbf{40.2} & \textbf{49.5} \\
\quad \textbf{D-\morl (Ours)}   & \underline{47.8} & \underline{63.4} & \underline{51.4} & \textbf{55.2} & \textbf{51.8} & \underline{32.3} & \underline{39.8} & \underline{48.8} \\
\bottomrule
\end{tabular*}
\end{table*}

\subsection{Multi-Seed Significance}
\label{app:multiseed}

To verify that the main-text improvements are not an artifact of decoding randomness, we evaluate every trained checkpoint in three independent runs and report mean $\pm$ std in Table~\ref{tab:multiseed}.

\begin{table}[h]
\centering
\footnotesize
\setlength{\tabcolsep}{3.5pt}
\caption{Multi-seed evaluation on Search QA (EM \%, mean $\pm$ std over three independent runs). $^{*}$: ID; $^{\dagger}$: OOD. Best per column in \textbf{bold}.}
\label{tab:multiseed}
\begin{tabular}{lccccc}
\toprule
\textbf{Method} & \textbf{NQ}$^{*}$ & \textbf{HotpotQA}$^{*}$ & \textbf{MuSiQue}$^{\dagger}$ & \textbf{Bamboogle}$^{\dagger}$ & \textbf{Avg} \\
\midrule
\multicolumn{6}{l}{\textbf{Qwen2.5-3B-Ins}} \\
\quad \react~+~RL        & 39.93$\pm$0.41 & 42.84$\pm$0.48 & 18.72$\pm$0.52 & 35.54$\pm$0.44 & 37.88$\pm$0.27 \\
\quad \morl (uniform)    & 48.27$\pm$0.32 & 44.06$\pm$0.39 & 18.94$\pm$0.46 & 38.43$\pm$0.42 & 43.27$\pm$0.21 \\
\quad \textbf{D-\morl} & \textbf{49.24$\pm$0.29} & \textbf{45.57$\pm$0.37} & \textbf{23.46$\pm$0.51} & \textbf{38.94$\pm$0.38} & \textbf{44.63$\pm$0.24} \\
\midrule
\multicolumn{6}{l}{\textbf{Qwen2.5-7B-Ins}} \\
\quad \react~+~RL        & 44.06$\pm$0.43 & 40.47$\pm$0.49 & 20.74$\pm$0.55 & 34.13$\pm$0.46 & 42.42$\pm$0.28 \\
\quad \morl (uniform)    & 49.26$\pm$0.31 & 54.43$\pm$0.38 & 32.46$\pm$0.47 & 40.14$\pm$0.41 & 49.42$\pm$0.22 \\
\quad \textbf{D-\morl} & \textbf{51.32$\pm$0.33} & \textbf{56.84$\pm$0.36} & \textbf{34.17$\pm$0.49} & \textbf{41.24$\pm$0.39} & \textbf{50.36$\pm$0.25} \\
\bottomrule
\end{tabular}
\end{table}

Across all seeds and both model scales, \morl improves over the single-orchestration \react+RL baseline on every reported column, and D-\morl improves over uniform \morl on average.
A paired bootstrap test over the 7 benchmarks $\times$ 3 seeds gives $p < 0.01$ for \morl vs.\ \react+RL on every column and for D-\morl vs.\ uniform \morl on Avg, and $p < 0.05$ for every individual benchmark pair.

\subsection{Why Not Mutate Orchestrations Mid-Training?}
\label{app:mutation}

\begin{wrapfigure}{R}{0.42\linewidth}
\vspace{-1em}
\centering
\includegraphics[width=\linewidth]{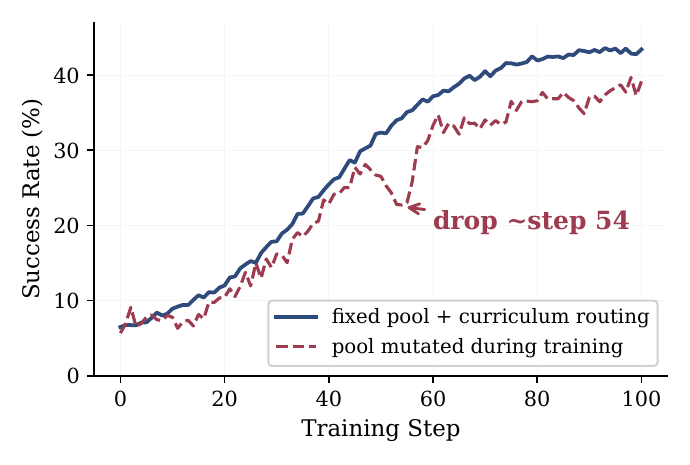}
\caption{Success-rate dynamics when the orchestration pool is mutated during training (dashed) vs.\ kept fixed under curriculum routing (solid), Search QA, Qwen2.5-3B-Ins. The mutated-pool run lags behind from the start, suffers a marked drop around step~54, and falls further behind thereafter.}
\label{fig:mutation}
\vspace{-1em}
\end{wrapfigure}

A natural alternative to routing a fixed pool is to mutate the pool itself during training, regenerating or editing orchestrations as the policy improves.
Figure~\ref{fig:mutation} contrasts the two designs.

Three compounding mechanisms drive the instability.
(i)~\emph{Statistic invalidation}: the discounted estimates $\tilde{\mu}_{c,i}$ summarize a reward history collected under the old orchestrations, so after a mutation the controller exploits stale beliefs for dozens of steps before the discount window catches up.
(ii)~\emph{Distribution discontinuity}: each orchestration defines a distinct trajectory grammar, so replacing pool members changes the support of the rollout distribution; advantages computed before and after the mutation are no longer comparable, injecting noise into every GRPO group that straddles the mutation point.
(iii)~\emph{Irreversibility}: as the early-winner trap shows (\S\ref{sec:analysis_passk}), once a scaffold's core mechanism atrophies, the policy's own behavior suppresses the very rollouts that would let it recover, so a mutation that lands the pool in such a regime cannot be undone by later edits.

Routing sidesteps all three by construction: arm identities, and hence the rollout grammar, never change, so statistics drift smoothly and the estimation error stays interpretable as tracking error rather than model error; every GRPO group is always formed from trajectories of a single, fixed orchestration; and a degraded arm is down-weighted rather than discarded, preserving the cross-orchestration transfer that joint training relies on.
This instability is the concrete reason behind our \emph{reconfigure, not rewrite} principle (\S\ref{sec:ucb_morl}): the curriculum should absorb capability drift through the allocation $\curr_{c,t}$, not through changes to the orchestrations themselves.

\subsection{Solution Coverage Across Training}
\label{app:passk}

\begin{figure*}[t]
\centering
\includegraphics[width=0.9\linewidth]{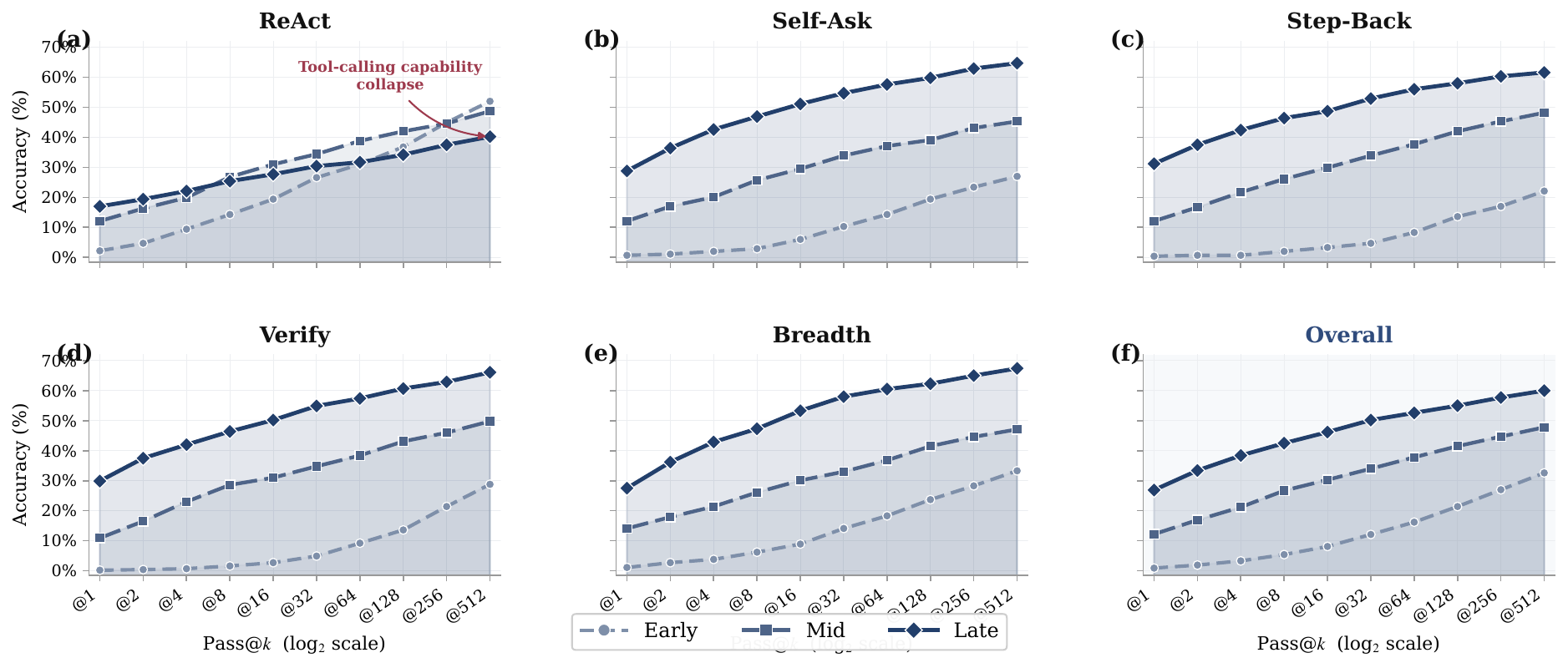}
\caption{Per-orchestration Pass@$K$ curves at three training stages (Early/Mid/Late) under \morl (Qwen2.5-3B-Instruct, Search QA).}
\label{fig:passk}
\end{figure*}

Pass@$K$ measures whether a model produces at least one correct answer among $K$ independent samples for the same question, directly quantifying the model's solution-space coverage rather than its average-case performance~\citep{chen2021evaluating}.
As shown in Figure~\ref{fig:passk}, for the vast majority of orchestrations, both Pass@1 and Pass@$K$ improve steadily across training checkpoints.
For the challenging multi-hop questions studied here, RL training has not yet saturated the model's performance ceiling even under the limited group-size budget used in practice, a pattern consistent with recent work suggesting that RL over complex reasoning tasks continues to unlock latent capabilities beyond what single-pass evaluation reveals~\citep{lightman2023lets,snell2024scaling}.
This unsaturated ceiling indicates that diversifying orchestrations to broaden the training signal is a meaningful direction for improving data utilization efficiency.

One notable exception is the \react orchestration on smaller models: its Pass@512 declines monotonically as training progresses even as Pass@1 continues to improve, indicating that the model converges toward a progressively narrowing set of solvable queries.
We find this pattern is closely associated with the tool-atrophy failure mode analyzed in \S\ref{sec:analysis_passk}.

\subsection{Fault Tolerance via D-UCB}
\label{app:ducb_fault}

As noted in \S\ref{sec:analysis_passk}, \react undergoes tool atrophy under single-orchestration RL, with search-call frequency decaying to near zero.
Under D-MORL, the D-UCB criterion detects this degradation through the declining discounted reward estimate $\tilde{\mu}_{\mathrm{react}}(t)$ and automatically down-weights \react's selection frequency, reallocating the rollout budget to orchestrations with stable reward trajectories.
The UCB exploration bonus ensures \react is still occasionally sampled, preserving the possibility of recovery if conditions change, without committing excessive compute to a temporarily degraded orchestration.
This mechanism is particularly valuable in practice: the automated orchestration generation stage may inadvertently introduce a small number of structurally suboptimal orchestrations, and even well-designed ones can exhibit transient instability under the distributional shifts induced by RL training; D-UCB gracefully handles both failure modes without manual intervention.

\subsection{D-UCB Configuration and Hyperparameter Ablations}
\label{app:ducb_ablation}

\paragraph{Default configuration.}
All D-\morl experiments select the top-$K = 3$ arms by D-UCB score out of $M = 5$ per query, with discount factor $\gamma = 1 - 1/\sqrt{T} \approx 0.955$ ($T = 500$) and exploration coefficient $\alpha = 1.0$.

\paragraph{Ablations.}
Table~\ref{tab:ducb_ablation} ablates each factor on Search QA (Qwen2.5-3B-Ins), holding the others at their defaults and using the same rollout-matched budget as Table~\ref{tab:main_searchqa}.

\begin{table}[!htbp]
\centering
\footnotesize
\setlength{\tabcolsep}{3.5pt}
\caption{D-UCB hyperparameter ablations on Search QA (Qwen2.5-3B-Ins, EM \%). Each block varies one factor with the others at their defaults ($K = 3$, $\gamma \approx 0.955$, $\alpha = 1.0$). Best per column in \textbf{bold}.}
\label{tab:ducb_ablation}
\begin{tabular}{lcccc}
\toprule
\textbf{Variant} & \textbf{Avg} & \textbf{HotpotQA} & \textbf{MuSiQue} & \textbf{Bamboogle} \\
\midrule
\multicolumn{5}{l}{\textit{Top-$K$ (of $M = 5$)}} \\
\quad $K = 1$          & 41.5 & 42.9 & 19.8 & 35.6 \\
\quad $K = 2$          & 43.7 & 44.8 & 22.4 & 37.4 \\
\quad $K = 3$ (default) & \textbf{44.7} & \textbf{45.6} & \textbf{23.5} & \textbf{39.0} \\
\quad $K = 4$          & 44.4 & 45.3 & 22.9 & 38.7 \\
\quad $K = 5$ (= uniform) & 43.3 & 44.1 & 19.0 & 38.5 \\
\midrule
\multicolumn{5}{l}{\textit{Discount factor $\gamma$}} \\
\quad $\gamma = 0.90$  & 44.5 & 45.2 & 23.0 & 38.5 \\
\quad $\gamma = 0.95$  & \textbf{44.7} & 44.9 & \textbf{24.1} & 38.8 \\
\quad $\gamma \approx 0.955$ (default) & \textbf{44.7} & \textbf{45.6} & 23.5 & \textbf{39.0} \\
\quad $\gamma = 0.98$  & 44.6 & \textbf{45.6} & 23.1 & 38.5 \\
\quad $\gamma = 1.0$   & 44.1 & 44.6 & 21.8 & 38.1 \\
\midrule
\multicolumn{5}{l}{\textit{Exploration coefficient $\alpha$}} \\
\quad $\alpha = 0.25$  & 44.5 & 44.7 & 23.3 & 38.8 \\
\quad $\alpha = 0.5$   & 44.6 & 45.0 & \textbf{23.8} & 38.6 \\
\quad $\alpha = 1.0$ (default) & \textbf{44.7} & \textbf{45.6} & 23.5 & \textbf{39.0} \\
\quad $\alpha = 2.0$   & 44.0 & 44.6 & 23.2 & 38.0 \\
\quad $\alpha = 4.0$   & 41.9 & 42.5 & 20.4 & 36.2 \\
\bottomrule
\end{tabular}
\end{table}

Three observations follow.
First, $K = 5$ reduces D-UCB to uniform allocation over the full pool and exactly recovers uniform \morl, while $K = 3$ gives the best average; performance degrades gently on both sides, indicating a robust rather than sharp optimum.
Second, $\gamma \approx 0.955$ follows the slow-drift recommendation of~\citet{garivier2011ucb} (Appendix~\ref{app:hyperparams}), with $\gamma = 0.95$ statistically indistinguishable; the undiscounted limit $\gamma = 1.0$ cannot track the drift and loses the most on the high-drift OOD sets.
Third, intermediate exploration is best on average ($\alpha = 1.0$, with $\alpha = 0.5$ close behind), while over-exploration ($\alpha = 4.0$) clearly dilutes the budget.

\begin{finalgroup}
\subsubsection{Routing-Strategy Comparison and Rollout Share Dynamics}
\label{app:routing_controls}
To examine how routing adapts to changes in the shared policy during RL, we compare random 3-of-5, standard UCB, sliding-window UCB, and D-UCB. Random selection ignores orchestration feedback, standard UCB accumulates the full history, and the latter two update effectiveness estimates using a recent window or exponential forgetting. These controls examine the role of tracking policy--orchestration compatibility and how the two forgetting mechanisms affect curriculum allocation.

Table~\ref{tab:routing_controls} compares end-to-end Search QA performance using Qwen2.5-3B-Instruct, NQ/HotpotQA training data, and the same five-orchestration pool. Training, evaluation, and the total rollout budget follow main-text Table~\ref{tab:main_searchqa}, with $K=3$ and $N=4$.

\begin{table}[ht]\centering\scriptsize
\setlength{\tabcolsep}{2.5pt}
\caption{\color{black} Routing-strategy comparison on Search QA (Qwen2.5-3B, EM \%). Settings and total rollout budget follow main-text Table 1, with K=3 and N=4. Random 3-of-5 samples uniformly without replacement; sliding-window UCB uses a 50-step window.}\label{tab:routing_controls}
\begin{tabular*}{\linewidth}{@{\extracolsep{\fill}}lrrrrrrrr@{}}\toprule
Scheduler & NQ$^*$ & TriviaQA$^\dagger$ & PopQA$^\dagger$ & HotpotQA$^*$ & 2Wiki$^\dagger$ & MuSiQue$^\dagger$ & Bamboogle$^\dagger$ & Avg\\\midrule
Random 3-of-5 & 48.0 & 63.2 & 51.0 & 44.6 & 39.8 & 20.8 & 38.6 & 43.7\\
UCB & 48.8 & 63.2 & 50.8 & 45.1 & 40.0 & 21.7 & 38.0 & 43.9\\
Sliding-window UCB & 49.0 & 64.0 & 51.0 & 45.6 & 39.8 & 22.9 & 38.8 & 44.4\\
D-UCB & 49.3 & 63.8 & 51.2 & 45.6 & 40.4 & 23.5 & 39.0 & 44.7\\\bottomrule
\end{tabular*}\end{table}

\paragraph{Routing comparison.}
In Table~\ref{tab:routing_controls}, sliding-window UCB and D-UCB modestly outperform random 3-of-5 and standard UCB on average. This pattern supports the importance of tracking policy--orchestration compatibility promptly: random selection cannot distinguish stage-dependent effectiveness, while full-history estimates can retain early advantages and delay reallocation. Recent windows and exponential forgetting reduce the influence of stale feedback. D-UCB has a further modest lead in mean performance, making exponential forgetting a suitable choice for this curriculum. Figure~\ref{fig:routing_illustration} further visualizes the difference between the two recent-feedback strategies: D-UCB adjusts coverage as capabilities change, retains exploration of temporarily weaker members, and changes rollout shares more smoothly than sliding-window UCB.

\begin{figure*}[!htb]\centering
\includegraphics[width=\linewidth]{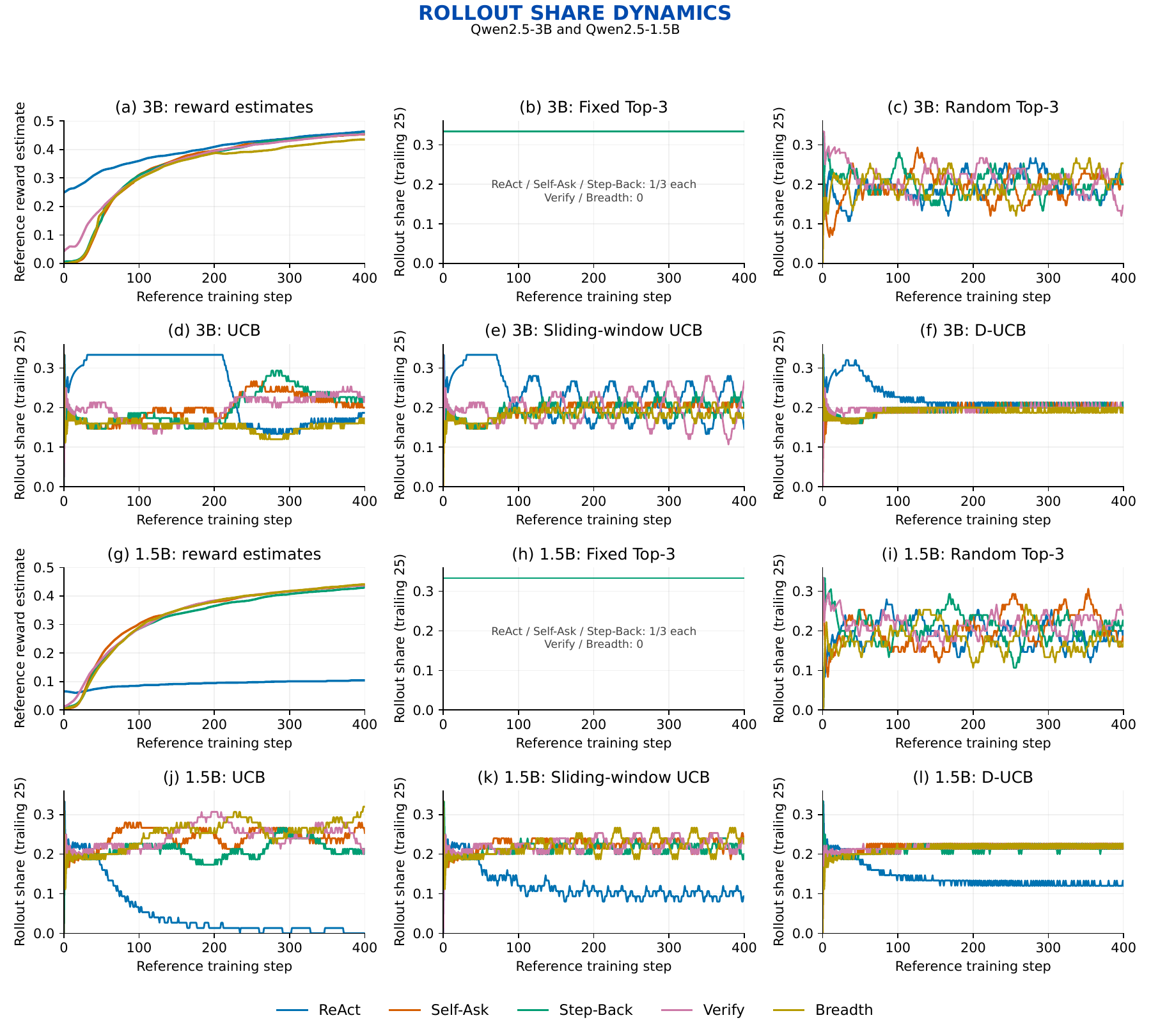}
\caption{\color{black} \textbf{Rollout share dynamics.} (a)--(f) use Qwen2.5-3B and (g)--(l) use Qwen2.5-1.5B. Panels (a) and (g) show the reward estimates. Each step selects $K=3$ orchestrations with $N=4$ trajectories per selected member.}\label{fig:routing_illustration}
\end{figure*}

\paragraph{Rollout share dynamics across training stages and model scales.}
For Qwen2.5-3B, panel (a) shows that ReAct initially provides higher rewards, while the other orchestrations improve rapidly and narrow the gap later. D-UCB in panel (f) allocates a larger rollout share to the initially familiar ReAct, then increases coverage of the other orchestrations as they become productive. ReAct's average share falls from about 29\% in steps 0--49 to about 20\% in steps 300--400, while the other shares approach 20\%. Self-Ask, Step-Back, and Verify receive slightly larger shares than ReAct in some later windows. The resulting curriculum shifts from an initially favored orchestration toward broad coverage as the policy learns to use more complex workflows.

For Qwen2.5-1.5B, panel (g) shows a different regime. ReAct remains at a low reward level while the other four orchestrations improve, consistent with the tool-use degradation discussed in Section~\ref{sec:analysis_passk} and the original scheduling analysis in Section~\ref{sec:ucb_dynamics}. D-UCB in panel (l) progressively reduces ReAct's rollout share and redirects rollouts toward the more productive members. In steps 300--400, ReAct receives about 12\% of rollouts and each remaining orchestration about 22\%. Thus, the same scheduling mechanism accommodates both the relatively balanced later-stage 3B regime and the uneven 1.5B regime.

\paragraph{Responsiveness, continued exploration, and rollout share stability.}
Fixed Top-3 in panels (b) and (h) cannot respond to either regime. Random Top-3 in panels (c) and (i) fluctuates around an equal 20\% share independently of changes in orchestration effectiveness. Full-history UCB in panel (d) retains a strong preference for 3B ReAct until roughly step 200, although the other reward curves have already narrowed the gap. In panel (j), its recent allocation to 1.5B ReAct becomes nearly zero, including zero-share windows near the end. Such sparse revisiting would delay detecting a later recovery: an orchestration that is poorly matched early can become useful as the shared policy develops stronger reasoning or tool-use capabilities. After initial exploration, D-UCB retains positive recent shares for every member in these comparisons. Discounting both reward sums and effective counts reduces stale influence while restoring exploration pressure for members that have not been selected recently.

Sliding-window UCB in panels (e) and (k) adapts to recent feedback but exhibits larger oscillations as observations leave its window. D-UCB in panels (f) and (l) changes rollout shares with smaller excursions while preserving the distinction between stronger and weaker members. Over steps 200--400, the peak-to-peak range of each member's rollout share is 1.3--2.7 percentage points for D-UCB across the two models, compared with 4.0--17.3 points for sliding-window UCB. These dynamics explain why exponential forgetting is a natural choice for this setting: it follows evolving policy--orchestration compatibility, retains opportunities to revisit temporarily weaker workflows, and avoids large allocation swings from hard window boundaries.
\end{finalgroup}

\subsection{Ablation on Compute Budget}
\label{sec:analysis_compute}
\begin{table*}[ht]
\centering
\footnotesize
\setlength{\tabcolsep}{1pt}
\caption{Compute-controlled comparison on Search QA (Qwen2.5-3B-Ins, EM\%). All configurations use the same rollout budget per query. $^{*}$: ID; $^{\dagger}$: OOD. Best result per column in \textbf{bold}.}
\label{tab:compute}
\begin{tabular*}{\textwidth}{@{\extracolsep{\fill}}l*{9}{c}@{}}
\toprule
\textbf{Method} & \textbf{Rollouts} & \textbf{NQ}$^{*}$ & \textbf{TriviaQA}$^{\dagger}$ & \textbf{PopQA}$^{\dagger}$ & \textbf{HotpotQA}$^{*}$ & \textbf{2Wiki}$^{\dagger}$ & \textbf{MuSiQue}$^{\dagger}$ & \textbf{Bamboogle}$^{\dagger}$ & \textbf{Avg} \\
\midrule
\react~+~RL ($N$=4)  & 4  & 42.7 & 57.7 & 42.0 & 36.8 & 36.3 & 14.6 & 30.5 & 37.2 \\
\react~+~RL ($N$=20) & 20 & 40.0 & 50.3 & 40.2 & 42.9 & 38.1 & 18.8 & 35.6 & 38.0 \\
\midrule
\textbf{\morl ($N$=4)} & 20 & \textbf{48.3} & \textbf{62.6} & \textbf{51.4} & \textbf{44.1} & \textbf{39.3} & \textbf{19.0} & \textbf{38.5} & \textbf{43.3} \\
\bottomrule
\end{tabular*}
\end{table*}

To verify that \morl's gains arise from orchestration diversity rather than an increased optimization budget, we design a strict compute-controlled experiment.
All configurations use the same total rollout count per query, with a primary comparison at $N_{\mathrm{total}}=20$ (\morl: 5~orch~$\times$~$N$=4; \react~+~RL: $N$=20), evaluated on Qwen2.5-3B-Ins across all seven Search QA benchmarks.
At an equal budget of 20 rollouts, \morl substantially outperforms \react~+~RL ($N$=20) by 5.3 average EM points, attributing the gain unambiguously to orchestration diversity rather than additional computation.

\subsection{Robustness to the Orchestration-Pool Generator}
\label{app:generator}

The orchestration pool in all main experiments is generated by Claude Opus 4.6 (\S\ref{sec:pool}).
To check that \morl's benefit does not hinge on this specific generator, we regenerate the pool with GPT-5.5 under the identical context and re-run the full pipeline.
Table~\ref{tab:generator} reports the results: the two pools perform within 0.2 EM points of each other on average, and per-benchmark differences are small and mixed in sign.

\begin{table}[h]
\centering
\footnotesize
\setlength{\tabcolsep}{1.5pt}
\caption{Final performance with orchestration pools produced by two different generators (Search QA, Qwen2.5-3B-Ins, EM \%). Best per column in \textbf{bold}.}
\label{tab:generator}
\begin{tabular*}{\textwidth}{@{\extracolsep{\fill}}l*{8}{c}@{}}
\toprule
\textbf{Pool Generator} & \textbf{NQ} & \textbf{TriviaQA} & \textbf{PopQA} & \textbf{HotpotQA} & \textbf{2Wiki} & \textbf{MuSiQue} & \textbf{Bamboogle} & \textbf{Avg} \\
\midrule
Claude Opus 4.6 & \textbf{48.3} & 62.6 & 51.4 & \textbf{44.1} & 39.3 & 19.0 & \textbf{38.5} & \textbf{43.3} \\
GPT-5.5           & 46.7 & \textbf{62.9} & \textbf{52.0} & 42.3 & \textbf{40.1} & \textbf{21.2} & 36.5 & 43.1 \\
\bottomrule
\end{tabular*}
\end{table}

The final performance of the two pools is close, and the experiment provides no sufficient evidence of a material performance difference.
\morl's benefit therefore does not depend on the incidental output of one specific generator: as long as the generated pool covers structurally sound orchestrations, the gain from joint multi-orchestration training remains stable.

\begin{figure*}[!htb]
\centering
\includegraphics[width=0.82\linewidth]{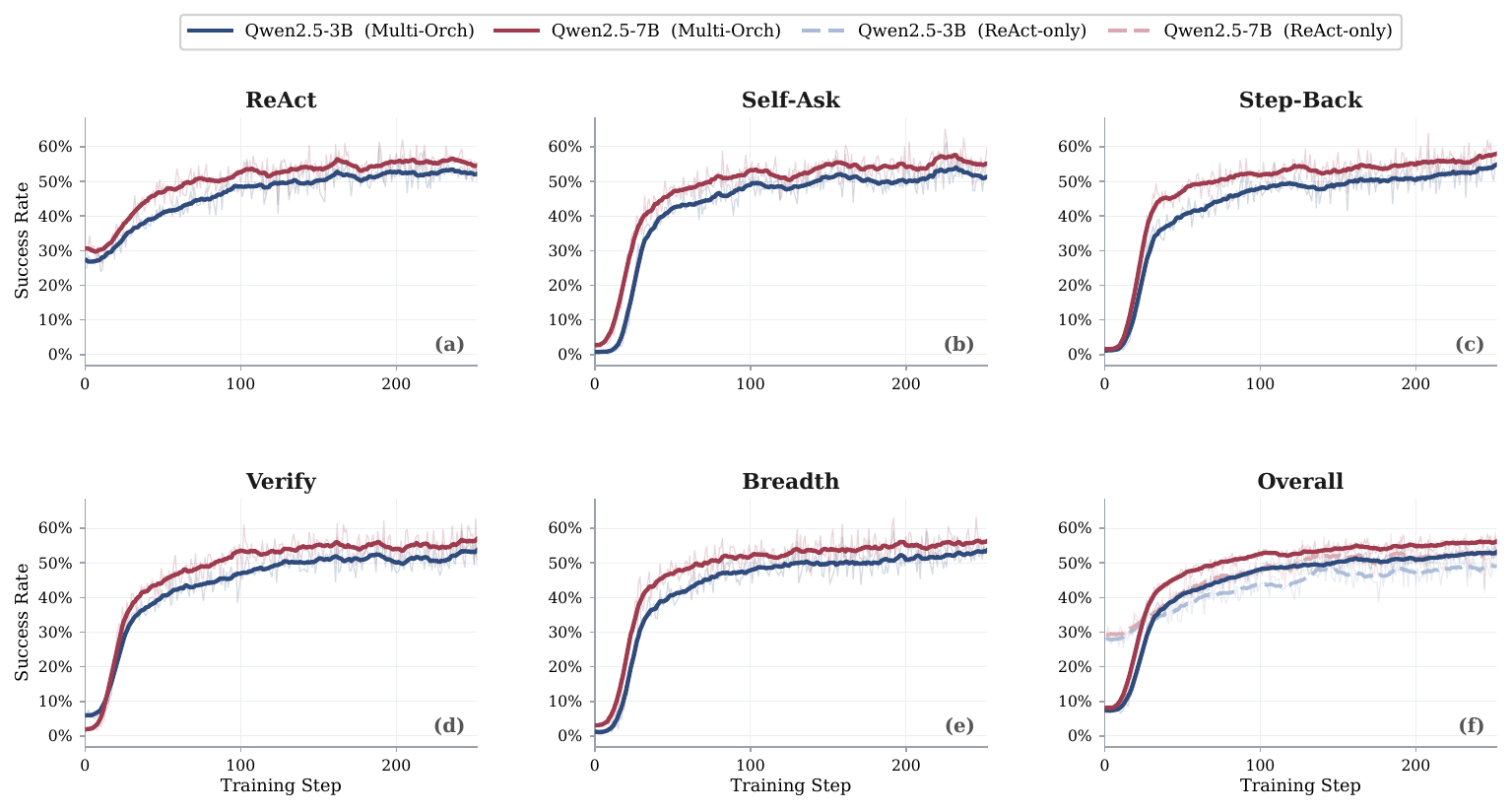}
\caption{Per-orchestration success rate over training steps on the Search QA training set. Panels (a)--(e) show each orchestration individually; panel (f) shows the overall average. Solid lines: \morl (Qwen2.5-\{3B,7B\}-Ins); dashed lines: single-orchestration baselines.}
\label{fig:training_curves}
\end{figure*}

\subsection{Generalization Analysis Details}
\label{app:generalization}

\label{app:fix3_generalization}

We probe structural generalization by fixing four training configurations and evaluating each under all five inference-time orchestrations on the Search QA OOD split (Qwen2.5-3B), yielding a 4~(training)~$\times$~5~(test orchestration) cross-evaluation matrix (Figure~\ref{fig:radar}).
The four configurations are: \react-only (single-orchestration RL baseline); \morl~(Fix-3), trained jointly on \react, \selfask, and \stepback, with \verify and \breadth deliberately withheld as orchestration-OOD test conditions; \morl-Full, trained on all five orchestrations; and D-MORL, trained on all five with D-UCB routing.
When inference uses an orchestration unseen during training, \react-only collapses sharply on all four OOD orchestrations, producing a heavily spiked polygon (Figure~\ref{fig:radar}(a)).

Crucially, expanding the training pool from a single orchestration to just three orchestrations (\morl Fix-3) already eliminates most of this collapse: on the two orchestrations that Fix-3 never trained on (\verify and \breadth), OOD accuracy jumps from 10.0 and 21.1 (\react-only) to 38.0 and 43.3 (Fix-3), substantially closing the gap toward the fully-trained \morl-Full values of 49.2 and 49.1 (Figure~\ref{fig:radar}(b) vs.\ (a) and (c)).
This rapid saturation reveals two important properties: first, even a compact, diverse training pool is sufficient to induce largely orchestration-agnostic reasoning; second, dynamically selecting a small orchestration subset, as in D-MORL, can attain strong structural generalization while keeping the training rollout budget tractable.

\morl-Full, trained on all five orchestrations, maintains near-uniform OOD accuracy across all test orchestrations and closely approximates a regular pentagon (Figure~\ref{fig:radar}(c)), suggesting that orchestration robustness tends to improve with pool diversity.

\subsection{RL Training Curves}
\label{app:training_curves}

Figure~\ref{fig:training_curves} presents per-orchestration success rate trajectories over training steps on the Search QA training set, comparing \morl against single-orchestration baselines at both 3B and 7B scales.

At step~0, \react enters training with the highest initial reward ($\approx$0.20) because it is the closest to the base model's pre-training format.
Complex orchestrations (\selfask, \breadth, \verify) start lower ($\approx$0.01--0.03) due to the additional structural constraints they impose.
By step~$\approx$200 the complex orchestrations converge to comparable reward levels, reflecting the model's acquisition of diverse tool-use strategies.
This indicates that the initial success rate cannot fully predict an orchestration's upper bound: more constrained orchestrations may possess greater potential and should not be prematurely discarded.

\end{document}